\documentclass[10pt,twocolumn,letterpaper]{article}

\newif\ifpdfbuild
\ifdefined\pdfoutput\ifnum\pdfoutput=1 \pdfbuildtrue \else \pdfbuildfalse \fi
\else \pdfbuildfalse \fi

\usepackage[pagenumbers]{cvpr}  

\usepackage{graphicx}
\usepackage{caption} 
\usepackage{stfloats} 

\usepackage{booktabs}
\usepackage{graphicx}
\usepackage[table]{xcolor}
\ifpdfbuild\usepackage{fontawesome5}\fi
\providecommand{\faGlobe}{}\providecommand{\faGithub}{}

\definecolor{bridgewarm}{HTML}{B86B4B}

\definecolor{duetred}{HTML}{F2AAAA}
\definecolor{duetblue}{HTML}{CAC5F5}
\definecolor{duetgreen}{HTML}{C3E9C2}
\definecolor{bridgeblue}{HTML}{285FA6}

\newcommand{\best}[1]{\cellcolor{duetred}\textbf{#1}}
\newcommand{\second}[1]{\cellcolor{duetblue}\textbf{#1}}
\newcommand{\third}[1]{\cellcolor{duetgreen}\textbf{#1}}

\usepackage{bibunits}
\definecolor{cvprblue}{rgb}{0.21,0.49,0.74}
\usepackage[pagebackref,breaklinks,colorlinks,allcolors=cvprblue]{hyperref}

\def\confName{CVPR}
\def\confYear{2027}

\ifpdfbuild
\makeatletter
\newcount\preprint@shipped
\newdimen\preprint@x
\AtBeginDocument{\preprint@x=\dimexpr 1in+\oddsidemargin\relax}
\AddToShipoutPicture{%
  \global\advance\preprint@shipped\@ne
  \ifnum\preprint@shipped>\@ne
    \AtPageUpperLeft{%
      \put(\preprint@x,\LenToUnit{-30pt}){\small\itshape Preprint}%
    }%
  \fi
}
\fi
\makeatother

\title{Unifying Trajectory and Distribution Supervision for Efficient Two-Step Diffusion Generation}

\author{
Zhijun Song\textsuperscript{1,*},
Yinbo Liu\textsuperscript{1,2,*},
Peng Zhang\textsuperscript{1,$\dagger$,$\ddagger$},
Yang Zhou\textsuperscript{1},\\
Fei Wang\textsuperscript{1},
Daiguo Zhou\textsuperscript{2},
Jian Luan\textsuperscript{1}\\[0.35em]
\textsuperscript{1}MiLM Plus, Xiaomi Inc.\,$\cdot$\,%
\textsuperscript{2}School of Computer Science, Wuhan University\\[0.3em]
{\small \textsuperscript{*}\,Equal contribution\,$\cdot$\,%
\textsuperscript{$\dagger$}\,Corresponding author\,$\cdot$\,%
\textsuperscript{$\ddagger$}\,Project leader}
}

\newcommand{\titlesummary}{%
  same 2 NFE\,$\cdot$\,1.84\,s per video\,$\cdot$\,%
  trajectory + distribution\,$\cdot$\,0 extra modules}

\newcommand{\authorlinks}{%
  \href{https://pixctrol.github.io/StepBridge}{%
    \textcolor{cvprblue}{\faGlobe}\hspace{0.3em}\textcolor{black}{Project Page}}%
  \hspace{1.2em}%
  \href{https://github.com/PixCtrol/StepBridge}{%
    \textcolor{black}{\faGithub}\hspace{0.3em}\textcolor{black}{Code}}%
  \hspace{1.2em}%
  \href{https://huggingface.co/VisualGenMi/StepBridge-2step-LoRA}{%
    \raisebox{-0.18em}{\includegraphics[height=1.05em]{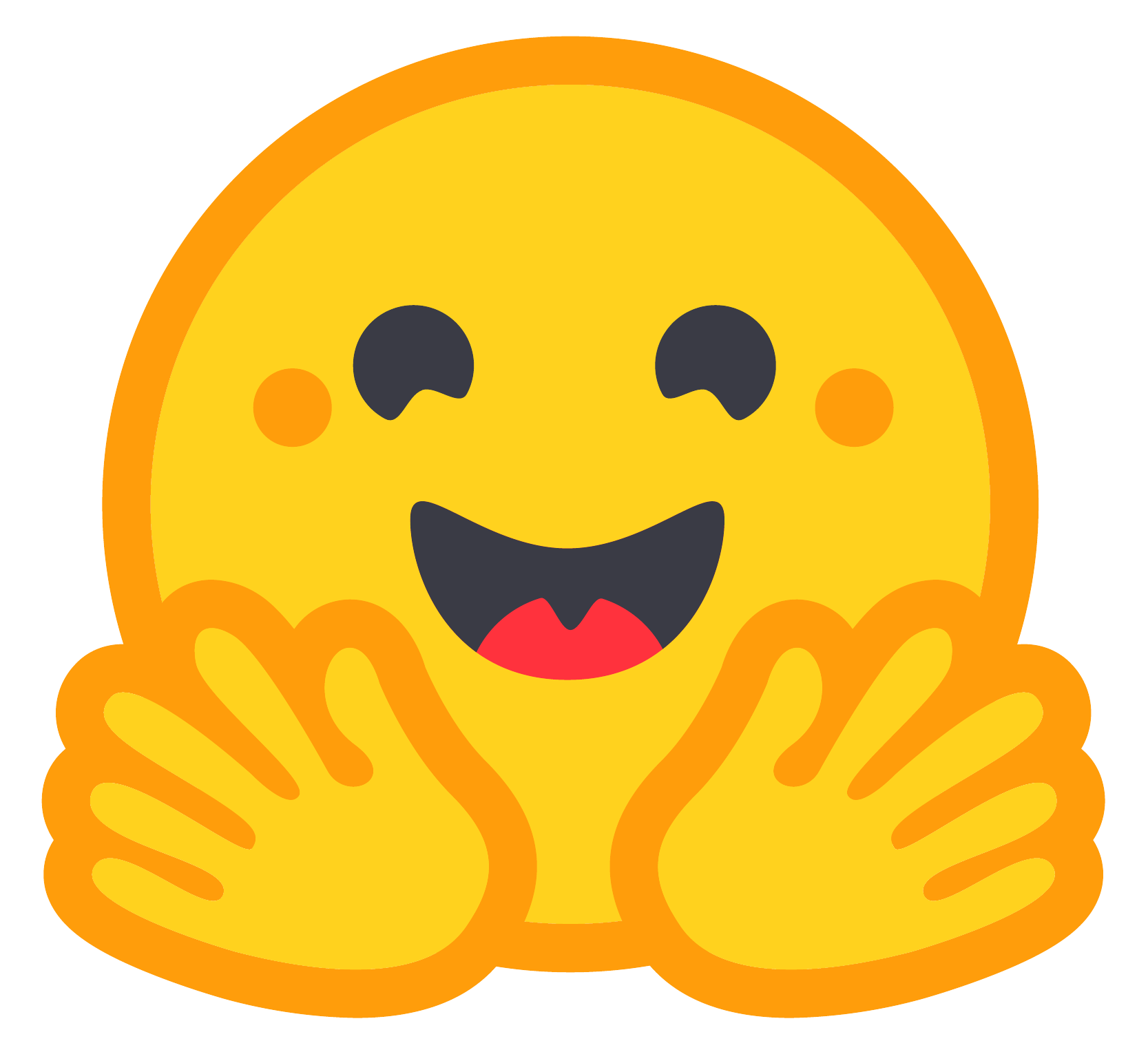}}%
    \hspace{0.3em}\textcolor{black}{Model}}%
}

\ifpdfbuild
\makeatletter
\def\@maketitle{%
   \newpage
   \null
   \vspace*{-30pt}%
   \noindent
   \includegraphics[height=16pt]{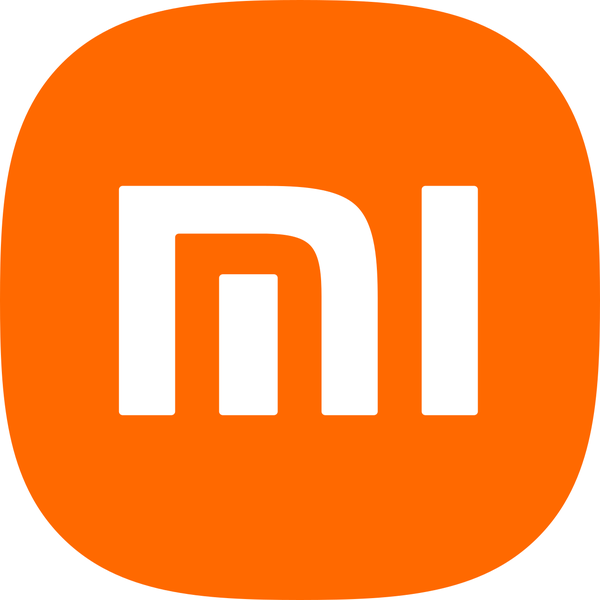}%
   \hfill
   \raisebox{4.75pt}{\small\itshape Preprint}\par
   \prevdepth=-1000pt
   \vskip 2pt
   \noindent\rule{\linewidth}{0.6pt}\par
   \prevdepth=-1000pt
   \vskip 13pt
   \begin{center}
      {\Large \bf \@title \par}
      \vspace*{7pt}
      {\normalsize\authorlinks\par}
      \vspace*{9pt}
      {\large
        \lineskip .5em
        \begin{tabular}[t]{c}
          \@author
        \end{tabular}
        \par}
      \vskip .5em
      \vspace*{3pt}
      {\normalsize\titlesummary\par}
      \vspace*{6pt}
   \end{center}
}
\fi
\makeatother

\newif\ifincludesupplement
\includesupplementtrue
\newcommand{\suppref}[2]{%
  \ifincludesupplement
    \hyperref[#1]{~#2}%
  \else
    ~#2%
  \fi
}

\begin{document}

\ifpdfbuild
\twocolumn[
  \maketitle
  \vspace{-2pt}
  \centering
  {\parbox{\linewidth}{
    \centering
    \includegraphics[width=1\linewidth]{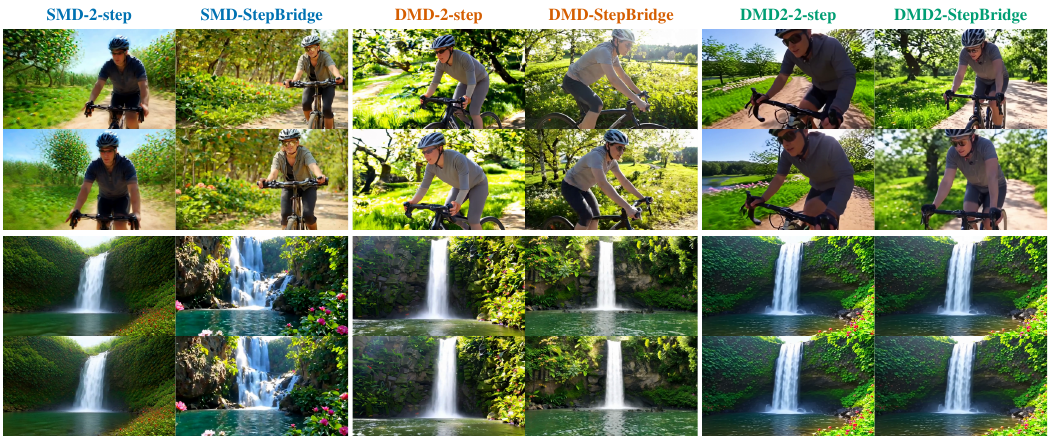}
    \captionof{figure}{Qualitative comparison of two-step video generation across SMD, DMD, and DMD2. Each pair shows the base student and its StepBridge-enhanced counterpart under matched prompts and initial noise.}
    \vspace{1em}
    \label{fig:teaser}
  }}
]
\else
\maketitle
\begin{figure*}[t]
  \centering
  \includegraphics[width=\linewidth]{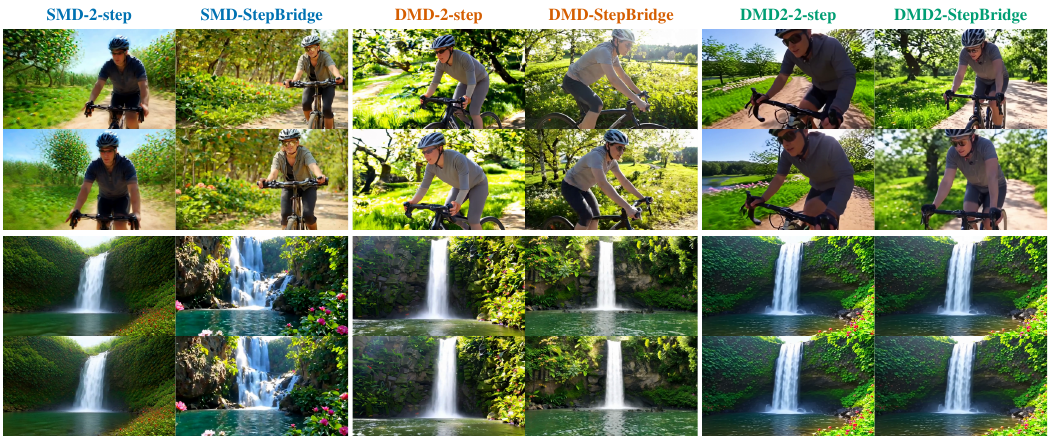}
  \caption{Qualitative comparison of two-step video generation across SMD, DMD, and DMD2. Each pair shows the base student and its StepBridge-enhanced counterpart under matched prompts and initial noise.}
  \label{fig:teaser}
\end{figure*}
\fi

 \begin{abstract}
Compressing video generation into just two steps requires a student model to learn coherent generation trajectories while preserving the quality of the output distribution under a severely limited sampling budget. However, a multi-step teacher provides rich trajectory supervision that may not fully align with the student's compressed sampling process. Conversely, a pre-distilled few-step generator provides a high-quality distributional reference but lacks explicit guidance on the student's generation trajectory. To address these challenges, we propose StepBridge, a few-step distillation framework that combines trajectory-level and distribution-level supervision. Specifically, we perform on-policy distillation (OPD) along student-induced proxy trajectories to preserve trajectory-aware learning, while introducing DMD-style endpoint matching against a frozen reference generator to anchor the student's output distribution. Furthermore, we design adaptive gradient scaling and asymmetric gradient projection to coordinate the optimization of these complementary supervision signals. The frozen reference generator also serves to initialize the student model, while all auxiliary components are discarded after training. Experiments demonstrate consistent improvements in two-step video generation across both purely trajectory-based and purely distribution-based few-step distillation methods, without introducing additional inference overhead.
\end{abstract}

\section{Introduction}

Diffusion and flow-based generative models have advanced image and video synthesis by learning to transform simple noise distributions into complex data distributions \cite{ho2020ddpm,song2021sde,lipman2023flowmatching,rombach2022ldm}. Recent text-to-video systems, including Video Diffusion Models, Imagen Video, Stable Video Diffusion, CogVideoX, and Wan, demonstrate increasingly realistic appearance and coherent temporal dynamics \cite{ho2022video,ho2022imagenvideo,blattmann2023stablevideo,yang2025cogvideox,wan2025}. However, their iterative sampling procedures require repeated evaluations of large spatiotemporal networks. Reducing the number of function evaluations (NFEs) is therefore essential for practical high-quality video generation.

Few-step distillation transfers an expensive generative process into a student requiring only a small number of evaluations. Fast samplers such as DDIM and DPM-Solver reduce numerical integration costs \cite{song2021ddim,lu2022dpmsolver}, while distillation methods directly compress the generative process. Progressive Distillation learns larger transitions from a teacher, whereas consistency-based approaches map points along probability-flow trajectories to a common endpoint \cite{salimans2022progressive,song2023consistency,luo2023lcm,song2024scm,kim2024ctm}. Other approaches employ rectified flows, adversarial supervision, or step-conditioned transitions \cite{liu2023rectifiedflow,liu2024instaflow,sauer2023add,sauer2024ladd,frans2025shortcut}. Despite these advances, two-step video generation remains challenging, as each student transition must cover a broad generative interval while preserving visual details and temporal coherence.

Recent work has extended few-step distillation to video generation through consistency distillation, reward feedback, conditional flow transitions, and distribution matching \cite{li2024t2vturbo,ding2025dollar,nie2026tmd,fan2026phaseddmd,wang2026vdot,you2026adaptive,anyflow2026,pdd2026}. Simplified Matching Distillation (SMD) demonstrates that on-policy velocity regression with a training-only Pivot representation provides an effective basis for few-step video generation \cite{zhang2026smd}. Meanwhile, Distribution Matching Distillation (DMD) and DMD2 optimize the student distribution through score-based matching without requiring pointwise trajectory correspondence \cite{yin2024dmd,yin2024dmd2}. These methods provide complementary supervision: on-policy distillation captures local dynamics along student-induced trajectories, whereas distribution matching constrains the overall output distribution.

However, these supervision signals play distinct roles under an extremely limited sampling budget. On-policy distillation (OPD) queries the teacher at student-induced states, providing trajectory-aware targets \cite{li2026diffusionopd,wei2026stepopd}, but does not explicitly constrain the final output distribution. Conversely, distribution matching provides endpoint-level guidance without specifying how the student should traverse its coarse sampling intervals. Jointly optimizing these objectives can also introduce conflicting gradients. We therefore separate their supervisory roles: an original multi-step teacher provides local trajectory guidance, while a frozen higher-step distilled generator serves as an endpoint distribution reference. This enables a single student to benefit from both trajectory-aware learning and explicit distribution alignment.

We introduce \textbf{StepBridge}, a higher-step endpoint anchoring framework for few-step distillation. A frozen four-step generator serves a dual role by initializing the two-step student and providing endpoint samples for an anchor flow estimator. Meanwhile, an original multi-step teacher supplies velocity targets along student-induced proxy trajectories constructed using a training-only Pivot decoder. A second flow estimator tracks the evolving student endpoint distribution, and the difference between the two estimators' denoised predictions yields a DMD-style distribution-matching pseudo-gradient. We combine this signal with trajectory-oriented distillation and coordinate their contributions through adaptive gradient scaling and asymmetric gradient projection. This design enables endpoint distribution anchoring and trajectory-aware optimization while preserving the original two-step inference procedure. All auxiliary networks and representations are discarded after training.

Our contributions are threefold:
\begin{itemize}
    \item We introduce higher-step endpoint anchoring for few-step video distillation, using a frozen four-step generator as an endpoint distribution reference for a two-step student, alongside trajectory supervision from an original multi-step teacher.
    \item We develop a unified framework combining endpoint distribution matching with segment-wise on-policy distillation, coordinated through adaptive gradient scaling and asymmetric gradient projection.
    \item We evaluate StepBridge across SMD (trajectory-based initialization), DMD (distribution-based initialization), and DMD2 (initialization with real data), demonstrating improvements in two-step generation quality and analyzing diversity, initialization, gradient interactions, and inference efficiency.
\end{itemize}

\section{Related Work}
\label{sec:related_work}

\subsection{Few-Step Diffusion Distillation}
Diffusion sampling can be accelerated either by improving the numerical solver or by distilling the sampling process into a compact student. DDIM and DPM-Solver reduce the number of evaluations required by the original network, while retaining the underlying model \cite{song2021ddim,lu2022dpmsolver}. Progressive Distillation takes a different route: it trains a student to reproduce multiple teacher transitions with a single, larger transition \cite{salimans2022progressive}. Consistency Models learn mappings that remain consistent along probability-flow trajectories, with extensions to latent diffusion and continuous-time formulations \cite{song2023consistency,luo2023lcm,song2024scm}. Consistency Trajectory Models further expose trajectory information across different time intervals \cite{kim2024ctm}. Other one- and few-step formulations use rectified-flow reflow, adversarial supervision, or step-conditioned transitions, as in InstaFlow, ADD, LADD, and Shortcut Models \cite{liu2023rectifiedflow,liu2024instaflow,sauer2023add,sauer2024ladd,frans2025shortcut}. These methods differ in their training targets and parameterizations, but share the goal of retaining sample quality under a reduced inference budget.

\subsection{Few-Step Video Generation}
Video distillation must preserve temporal structure in addition to frame-level appearance. T2V-Turbo incorporates mixed reward feedback into consistency distillation, while DOLLAR combines variational score distillation, consistency distillation, and latent reward optimization \cite{li2024t2vturbo,ding2025dollar}. Transition Matching Distillation models few-step transitions as conditional flows \cite{nie2026tmd}; Phased DMD performs distribution matching over separate noise intervals \cite{fan2026phaseddmd}. VDOT uses optimal transport, and Adaptive Video Distillation combines distribution matching with adaptive regression and temporal regularization \cite{wang2026vdot,you2026adaptive}. Recent approaches further explore complementary training objectives and transition parameterizations. rCM combines continuous-time consistency with score distillation to improve fine-detail generation while retaining diversity, although its consistency training involves additional Jacobian-vector product (JVP) computation \cite{zheng2026rcm}. AnyFlow learns flow-map transitions over arbitrary time intervals and employs on-policy backward simulation, but requires a dedicated flow-map training stage and can be affected by distribution shifts in external training data \cite{anyflow2026}. Parallel Decoding Distillation predicts multiple denoising steps per evaluation \cite{pdd2026}. SMD provides a complementary trajectory-based approach through on-policy velocity regression and a training-only Pivot representation \cite{zhang2026smd}. StepBridge builds on these advances by adding distribution anchoring to existing few-step students to improve two-step generation quality.

\begin{figure*}[t]
    \centering
    \includegraphics[width=0.9\textwidth]{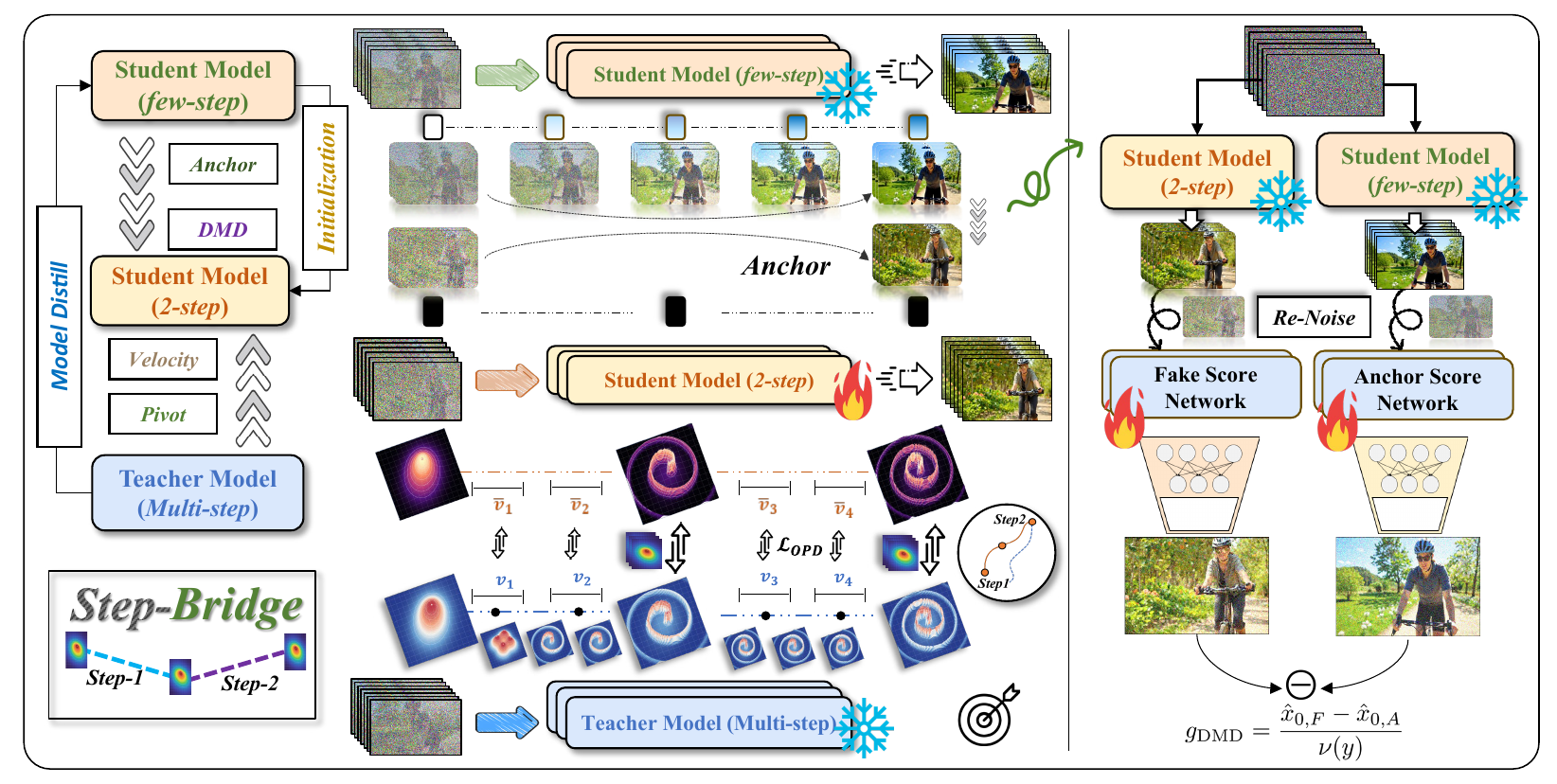}
     \vspace{-2mm}
    \caption{StepBridge combines on-policy trajectory supervision with a frozen higher-step endpoint anchor. The Pivot decoder, reference generator, and auxiliary score networks are used during training; inference retains only the two-step student.}
    \label{fig:stepbridge}
    \vspace{-3mm}
\end{figure*}

\subsection{Distribution Matching and On-Policy Supervision}
DMD formulates distillation as score-based distribution matching between teacher and student samples; DMD2 improves fake-score estimation and the optimization procedure \cite{yin2024dmd,yin2024dmd2}. These objectives provide distribution-level guidance without requiring paired trajectories. OPD takes a complementary view: it queries the teacher at student-induced states, aligning the student with the teacher where the student actually samples. Recent formulations analyze OPD through transition-level divergence and richer output or representation targets \cite{li2026diffusionopd,wei2026stepopd}. SMD shows that this trajectory-level supervision can be implemented efficiently for few-step video generation, using a Pivot representation to obtain intermediate teacher queries without changing the deployed sampler \cite{zhang2026smd}. DUET combines trajectory-oriented and distribution-oriented experts across different noise regions to balance quality and diversity \cite{li2026duet}. StepBridge instead uses a single student and directly combines the two signals: a frozen original multi-step teacher provides trajectory supervision, while a frozen pre-distilled few-step generator defines the endpoint distribution used for DMD-style matching. The resulting formulation couples student-induced trajectory learning with a fixed endpoint reference through a coordinated auxiliary update.

\section{Method}
\label{sec:method}

\subsection{Overview}
\label{sec:overview}
StepBridge transfers the endpoint distribution of a higher-step generator to a few-step student while preserving the student's original sampling procedure. Let $G_{\theta}$ denote the student generator and $G_A$ a frozen reference generator. Conditioned on a text prompt $c$, they produce
\begin{equation}
    \begin{aligned}
        x_S &= G_{\theta}(z_S,c), & x_S &\sim p_{\theta}(x\mid c),\\
        x_A &= G_A(z_A,c),       & x_A &\sim p_A(x\mid c),
    \end{aligned}
    \label{eq:student_reference}
\end{equation}
where $z_S$ and $z_A$ are sampled independently from the Gaussian prior. In our principal setting, $G_{\theta}$ uses two sampling steps and $G_A$ uses four. The four-step checkpoint supplies a natural student initialization and defines the frozen endpoint reference. A separate pretrained teacher $T_{\psi}$ supplies velocity targets for on-policy learning. The reference generator and teacher therefore contribute different information: one specifies the desired endpoint distribution, and the other describes the local generative dynamics along the student's trajectory.

Fig.~\ref{fig:stepbridge} shows how these two signals meet in a single student. We first train the student's coarse transitions through segment-wise on-policy distillation (OPD) \cite{li2026diffusionopd,zhang2026smd}. We then fit two auxiliary flow estimators to reference and student endpoints, respectively, and use their difference to form an anchored distribution-matching signal \cite{yin2024dmd,yin2024dmd2}. Gradient coordination determines how this auxiliary signal contributes to the student update. For the OPD-based instantiation, the student objective is
\begin{equation}
    \mathcal{L}_{\mathrm{student}}
    =\mathcal{L}_{\mathrm{OPD}}
    +\lambda_t^{\mathrm{eff}}\mathcal{L}_{\mathrm{DMD}},
    \label{eq:total_loss}
\end{equation}
where $\lambda_t^{\mathrm{eff}}$ is the effective weight applied to the distribution term. Anchor and fake score regression are separate auxiliary optimizations, rather than additional terms in the student loss. The same anchoring principle can also complement other base distillation objectives, as evaluated in Sec.~\ref{sec:experiments}.

  \begin{figure}[t]
    \centering
    \includegraphics[width=0.47\textwidth]{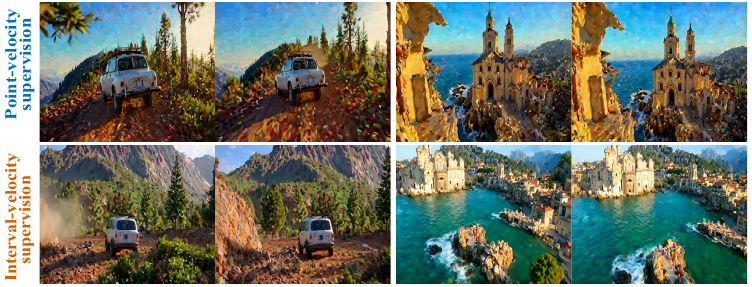}
    \vspace{-2mm}
    \caption{Two-step distillation with identical SMD initialization: comparison of point-velocity supervision (top) and interval-velocity supervision (bottom). Point-velocity supervision produces static content with texture flicker, whereas interval-velocity supervision yields coherent motion and stable structure.}
    \label{fig:smd_velo}
    \vspace{-4mm}
  \end{figure}

\subsection{Segment-wise On-Policy Distillation}
\label{sec:segment_opd}

Consider a student noise schedule $\sigma_0>\sigma_1>\cdots>\sigma_N=0$ and a transition from $\sigma_i$ to $\sigma_{i+1}$, with $\Delta\sigma_i=\sigma_{i+1}-\sigma_i$. The student predicts a base flow velocity $v_i=v_{\theta}(x_i,\sigma_i,c)$, which defines its Euler transition. To provide teacher supervision within this coarse interval, a training-only Pivot decoder uses the student's intermediate features to predict coefficients $b_{i,k}$ of a boundary-preserving residual path:
\begin{equation}
    \begin{aligned}
        \hat{x}_i(\alpha)
        &=x_i+\alpha\Delta\sigma_i v_i+q_i(\alpha),\\
        q_i(\alpha)
        &=\Delta\sigma_i\sum_{k=1}^{K}
          b_{i,k}\phi_k(\alpha),
    \end{aligned}
    \label{eq:pivot_proxy}
\end{equation}
where $\alpha\in[0,1]$ and $\phi_k(0)=\phi_k(1)=0$. Thus, the proxy trajectory preserves the Euler endpoints while providing intermediate training states.

Unlike point-wise velocity supervision in SMD \cite{zhang2026smd}, which may overlook motion variations within finite intervals, StepBridge adopts interval-averaged velocity supervision (Fig.~\ref{fig:smd_velo}). For a sampled window $[\alpha,\alpha+w]$, with $w>0$ and $\alpha+w\leq1$, the student and teacher velocities are defined as
\begin{equation}
    \begin{aligned}
        \bar v_{S,i}(\alpha,w)
        &=\frac{\hat{x}_i(\alpha+w)-\hat{x}_i(\alpha)}
                {w\Delta\sigma_i},\\
        \bar v_{T,i}(\alpha,w)
        &=T_\psi(x^T_{i,m},\sigma_m,c),
    \end{aligned}
    \label{eq:window_velocity}
\end{equation}
where $\sigma_m=\sigma_i+(\alpha+w/2)\Delta\sigma_i$ and $x^T_{i,m}$ is the teacher-guided midpoint state initialized from $\hat{x}_i(\alpha)$. The midpoint construction is detailed in Appendix~\suppref{sec:supp_method}{A}. As $w\rightarrow0$, this formulation recovers point-wise velocity supervision.

For $M$ sampled windows, the segment-wise OPD objective is
\begin{equation}
    \mathcal{L}_{\mathrm{OPD}}^{(i)}
    =\frac{1}{M}\sum_{j=1}^{M}
    d_{\beta}\!\left(
        \bar v_{S,i,j},\bar v_{T,i,j}
    \right),
    \label{eq:teacher_queries}
\end{equation}
where $d_{\beta}$ denotes a robust velocity distance. The next segment receives the detached Euler endpoint:
\begin{equation}
    x_{i+1}
    =\operatorname{sg}
    \bigl(x_i+\Delta\sigma_i v_i\bigr).
    \label{eq:segment_transition}
\end{equation}
This preserves on-policy sampling while avoiding backpropagation through the full trajectory. The Pivot decoder is used only during training.

\subsection{Anchored Distribution Matching}
\label{sec:anchored_dmd}
The trajectory objective determines how the student traverses each sampling interval. StepBridge adds an endpoint-level objective that directly relates the distribution of the resulting samples to the frozen four-step generator. The reference generator produces samples from $p_A(x\mid c)$, while the evolving student produces samples from $p_{\theta}(x\mid c)$. Two auxiliary flow estimators, $v_{\phi_A}$ and $v_{\phi_F}$, learn these respective distributions through rectified-flow regression \cite{lipman2023flowmatching,liu2023rectifiedflow}. For $x_0\sim p_A$ or $x_0\sim p_{\theta}$, let
\begin{equation}
    x_{\sigma}=(1-\sigma)x_0+\sigma\epsilon,
    \quad \epsilon\sim\mathcal{N}(0,I).
    \label{eq:fm_interpolation}
\end{equation}
The regression target is $\epsilon-x_0$, yielding
\begin{equation}
    \begin{aligned}
      \mathcal{L}_j
       &=\mathbb{E}_{x_j,\sigma,\epsilon}
          \bigl[\|v_{\phi_j}(x_{\sigma},\sigma,c)\\
       &\qquad\quad -(\epsilon-x_j)\|_2^2\bigr],
          \quad j\in\{A,F\}.
    \end{aligned}
    \label{eq:anchor_fake_objective}
\end{equation}
Here $x_A\sim p_A$ and $x_F\equiv x_S\sim p_{\theta}$. The anchor estimator follows the fixed reference distribution; the fake estimator tracks the current student. Their training samples are drawn through separate rollouts, and neither critic loss directly updates the student.

\providecommand{\pmstd}[1]{{\scriptsize$\pm#1$}}

\begin{table*}[t]
\centering
\caption{Comparison of VBench results between StepBridge variants and baselines.
The $\pm$ values denote the standard deviation over five random seeds.
Among NFE=2 methods, red, blue, and green indicate the best, second-best, and third-best scores, respectively.
}
\vspace{-2mm}
\label{tab:main_quality}
\footnotesize
\setlength{\tabcolsep}{3pt}
\renewcommand{\arraystretch}{0.90}
\setlength{\aboverulesep}{0.1ex}
\setlength{\belowrulesep}{0.2ex}
\setlength{\tabcolsep}{5pt}

\resizebox{\textwidth}{!}{%
\begin{tabular}{l c | c c c | c c c c c c}
\toprule
\textbf{Method}
& \textbf{NFE}
& \textbf{Total} $\uparrow$
& \textbf{Quality} $\uparrow$
& \textbf{Semantic} $\uparrow$
& \textbf{Su.Co.} $\uparrow$
& \textbf{Ba.Co.} $\uparrow$
& \textbf{Te.Fl.} $\uparrow$
& \textbf{Mo.Sm.} $\uparrow$
& \textbf{Dy.De.} $\uparrow$
& \textbf{Ae.Qu.} $\uparrow$ \\
\midrule

Wan2.1 Teacher (1.3B)
& 50 & 83.38 \pmstd{.20} & 84.11 \pmstd{.18} & 80.48 \pmstd{.45}
& 0.9571 & 0.9762 & 0.9956
& 0.9842 & 0.6111 & 0.6393 \\

\midrule

SMD
& 4 & 84.24 \pmstd{.15} & 85.54 \pmstd{.25} & 79.03 \pmstd{.51}
& 0.9649 & 0.9511 & 0.9924
& 0.9879 & 0.7500 & 0.6570 \\

DMD
& 4 & 83.72 \pmstd{.17} & 84.68 \pmstd{.26} & 79.88 \pmstd{.22}
& 0.9575 & 0.9560 & 0.9802
& 0.9783 & 0.7963 & 0.6429 \\

DMD2
& 4 & 84.26 \pmstd{.19} & 85.48 \pmstd{.15} & 79.39 \pmstd{.55}
& 0.9678 & 0.9616 & 0.9923
& 0.9868 & 0.7593 & 0.6529 \\

rCM
& 4 & 84.40 \pmstd{.22} & 85.20 \pmstd{.20} & 81.17 \pmstd{.30}
& 0.9525 & 0.9598 & 0.9900
& 0.9804 & 0.8333 & 0.6476 \\

AnyFlow
& 4 & 84.31 \pmstd{.12} & 85.10 \pmstd{.18} & 81.14 \pmstd{.45}
& 0.9773 & 0.9699 & 0.9924
& 0.9836 & 0.6389 & 0.6707 \\

\midrule

SMD
& 2 & 81.02 \pmstd{.33} & 82.82 \pmstd{.31} & 73.84 \pmstd{.98}
& 0.9593 & 0.9556 & \second{0.9931}
& \second{0.9893} & 0.6343 & 0.6162 \\

DMD
& 2 & 82.74 \pmstd{.07} & 83.77 \pmstd{.25} & 78.59 \pmstd{.69}
& 0.9559 & 0.9544 & 0.9805
& 0.9762 & \second{0.7500} & 0.6321 \\

DMD2
& 2 & 83.13 \pmstd{.02} & \third{84.43 \pmstd{.08}} & 77.94 \pmstd{.29}
& \second{0.9672} & \third{0.9583}
& \best{0.9951} & \third{0.9889}
& 0.6667 & 0.6305 \\

rCM
& 2 & \third{83.51 \pmstd{.27}} & 84.42 \pmstd{.24}
& \third{79.86 \pmstd{.65}}
& 0.9527 & 0.9552 & 0.9915
& 0.9808 & \third{0.7269} & 0.6470 \\

AnyFlow
& 2 & \second{83.64 \pmstd{.04}} & 84.31 \pmstd{.14}
& \best{80.97 \pmstd{.36}}
& \best{0.9756} & \best{0.9656}
& 0.9920 & 0.9840 & 0.5648
& \best{0.6651} \\

\midrule

\textbf{SMD + \textcolor{bridgewarm}{StepBridge}}
& 2 & 83.17 \pmstd{.25} & \second{84.60 \pmstd{.21}} & 77.43 \pmstd{.88}
& \third{0.9626} & \second{0.9597}
& \third{0.9930} & \best{0.9900}
& 0.6065 & \second{0.6523} \\

\textbf{DMD + \textcolor{bridgewarm}{StepBridge}}
& 2 & \best{83.78 \pmstd{.15}} & \best{84.75 \pmstd{.16}}
& \second{79.91 \pmstd{.52}}
& 0.9584 & 0.9548 & 0.9768
& 0.9783 & \best{0.7963}
& \third{0.6489} \\

\textbf{DMD2 + \textcolor{bridgewarm}{StepBridge}}
& 2 & 83.31 \pmstd{.12} & 84.27 \pmstd{.22} & 79.44 \pmstd{.44}
& 0.9607 & 0.9577 & 0.9912
& 0.9878 & 0.6389 & 0.6413 \\

\bottomrule
\end{tabular}%
}
\vspace{-4mm}
\end{table*}

For the student distribution update, an independent few-step rollout generates $y=G_{\theta}(z,c)$. We perturb $y$ to $y_{\sigma}=(1-\sigma)y+\sigma\epsilon$ and query both flow estimators at this same noisy endpoint. Their denoised predictions are
\begin{equation}
    \hat{x}_{0,j}=y_{\sigma}
       -\sigma v_{\phi_j}(y_{\sigma},\sigma,c),
    \quad j\in\{A,F\}.
    \label{eq:denoised_pair}
\end{equation}
The difference between these predictions defines the anchored DMD pseudo-gradient \cite{yin2024dmd,yin2024dmd2} and its stop-gradient regression surrogate:
\begin{equation}
    \begin{aligned}
       g_{\mathrm{DMD}}
       &=\frac{\hat{x}_{0,F}-\hat{x}_{0,A}}{\nu(y)},\\
       \mathcal{L}_{\mathrm{DMD}}
       &=\tfrac12\operatorname{MSE}
         \bigl(y,\operatorname{sg}(y-g_{\mathrm{DMD}})\bigr),
    \end{aligned}
    \label{eq:dmd_pseudogradient}
\end{equation}
where $\nu(y)$ normalizes the prediction gap per sample. The two flow estimators are treated as fixed when constructing this student update. As a result, the surrogate sends a distribution-level correction through the student endpoint, while the auxiliary networks are trained by Eq.~\eqref{eq:anchor_fake_objective}. The reference generator follows its native sampling schedule, independent of the student's schedule. DMD query noise levels and the gradient-carrying student transition are detailed in Appendix \suppref{sec:supp_method}{A}.

\subsection{Joint Optimization and Gradient Coordination}
\label{sec:gradient_coordination}
The trajectory and distribution objectives act on the shared trainable student parameters $\theta_s$. Denote their gradients by
\begin{equation}
    g_O=\nabla_{\theta_s}\mathcal{L}_{\mathrm{OPD}},
    \qquad
    g_D=\nabla_{\theta_s}\mathcal{L}_{\mathrm{DMD}}.
    \label{eq:two_gradients}
\end{equation}
StepBridge coordinates their contributions in magnitude and direction. Gradient magnitude balancing and conflict-aware projection have been studied in multi-objective optimization \cite{chen2018gradnorm,yu2020pcgrad}. We adapt these ideas asymmetrically to the distinct roles of the two objectives. First, a gradient-norm controller measures the effective DMD-to-OPD ratio and adapts the auxiliary weight. Second, asymmetric projection removes the component of $g_D$ opposing the OPD gradient, whenever $g_O^\top g_D<0$:
\begin{equation}
    \begin{array}{c@{\;}l@{\;}l}
      \tilde g_D
      &= g_D-\beta_s
        \dfrac{\min(0,g_O^\top g_D)}
             {\|g_O\|_2^2+\varepsilon}\,g_O,\\[2pt]
      g_{\mathrm{total}}
      &= g_O+\lambda_t^{\mathrm{eff}}\tilde g_D.
    \end{array}
    \label{eq:gradient_projection}
\end{equation}
Here $\beta_s\in[0,1]$ controls the projection strength and $\lambda_t^{\mathrm{eff}}=\lambda_t\gamma_t$ incorporates the optional introduction ramp $\gamma_t$. The OPD direction remains unchanged; the auxiliary gradient contributes its aligned and non-conflicting components. Gradient measurement and correction are performed in the shared student parameter space, rather than over the Pivot or score-network parameters.

The controller monitors the projected DMD contribution through
\begin{equation}
    \rho_t=\frac{\lambda_t\|\tilde g_D\|_2}
                 {\|g_O\|_2+\varepsilon},
    \label{eq:effective_gradient_ratio}
\end{equation}
and adjusts $\lambda_t$ toward a chosen contribution ratio. Its feedback update and optional calibration-based alternative appear in Appendix \suppref{sec:supp_method}{A}. Thus the trajectory objective remains the principal optimization signal, while anchored distribution matching supplies an explicitly coordinated endpoint correction. For other base distillation objectives, the same principle applies to their shared student gradients.

\paragraph{Parameterization and inference.}
The student inherits the trainable parameterization of its underlying distillation setup; the anchoring objective does not depend on whether the backbone is adapted through a parameter-efficient module or a larger trainable parameter set. The frozen reference, teacher, Pivot decoder, and auxiliary estimators are used only for training. At inference, the optimized student follows its original sampling schedule,
\begin{equation}
    \hat{x}=G_{\theta^*}(z,c;\mathcal{S}_S),
    \qquad \operatorname{NFE}=N=2,
    \label{eq:inference}
\end{equation}
without additional model evaluations.

\section{Experiments}
\label{sec:experiments}
We evaluate StepBridge on top of distilled SMD, DMD, and DMD2 models
\cite{zhang2026smd,yin2024dmd,yin2024dmd2},
focusing on the challenging two-step generation setting.
Beyond overall VBench performance, we examine whether higher-step
distribution anchoring transfers across different distillation
objectives, how its components affect student optimization, and
whether the resulting gains preserve the efficiency of the base
generator. The Wan2.1 1.3B model \cite{wan2025} is used as the
multi-step teacher in all cases.

\subsection{Experimental Setup}
\label{sec:exp_setup}
All videos are generated with 81 frames at 
$480\times832$ resolution. At inference, the StepBridge student model uses two Euler steps. A frozen four-step checkpoint initializes the student and provides reference endpoints for anchored distribution matching; a separate multi-step teacher provides OPD velocity targets. Each method is trained on a matched prompt pool and evaluated on a held-out VBench prompt set. We report VBench total score, quality, semantic alignment, subject and background consistency, motion smoothness, and dynamic degree. Cross-seed LPIPS and temporal flicker provide complementary measures of diversity and temporal stability. We compare with publicly available implementations of SMD, DMD, DMD2, rCM, and AnyFlow, and apply StepBridge two-step optimization to base methods such as SMD, DMD, and DMD2. Where the base method permits, we match the backbone, prompts, resolution, frame count, and training budget. In addition, each method retains its native student parameterization. All experiments are conducted on 8 H200 GPUs.

\subsection{Two-Step Inference Quality Results}
\label{sec:main_results}

Table~\ref{tab:main_quality} compares the 50-step teacher, five families of four-step and two-step distilled models, and the StepBridge-enhanced versions of three few-step models. Under the same two-step budget, StepBridge improves the VBench Total of SMD from $81.02$ to $83.17$ (\textcolor{red}{$+2.15$}), that of DMD from $82.74$ to $83.78$ (\textcolor{red}{$+1.04$}), and that of DMD2 from $83.13$ to $83.31$ (\textcolor{red}{$+0.18$}). Notably, among the compared methods, DMD + StepBridge achieves the highest two-step VBench Total ($83.78$) and Quality ($84.75$). Moreover, our DMD-StepBridge result of $83.78$ even surpasses its four-step counterpart's score of $83.72$. For SMD, this improvement recovers approximately two-thirds of the Total-score gap between its original two-step and four-step models. Although the metric improvement for DMD2 is modest, its subjective visual texture is improved.

\definecolor{bridgewarm}{HTML}{B86B4B}
\definecolor{bridgewarmbg}{HTML}{FBF3EE}

\begin{table}[t]
\centering
\caption{Cross-seed diversity and temporal consistency under two-step inference.}
\vspace{-2mm}
\label{tab:cross_seed_diversity}
\footnotesize
\setlength{\tabcolsep}{2pt}
\renewcommand{\arraystretch}{1.0}

\begin{tabular*}{\columnwidth}{@{\extracolsep{\fill}}lcccc@{}}
\toprule
\rowcolor{black!5}
\textbf{Method}
& \textbf{LPIPS} $\uparrow$
& \textbf{Subj. Cons.} $\uparrow$
& \textbf{Bg. Cons.} $\uparrow$
& \textbf{Flicker} $\downarrow$ \\
\midrule

SMD
& 0.636
& 0.9593 $\pm$ .0011
& 0.9556 $\pm$ .0009
& \underline{0.0069} $\pm$ .0005 \\

DMD
& 0.632
& 0.9559 $\pm$ .0010
& 0.9544 $\pm$ .0008
& 0.0195 $\pm$ .0005 \\

DMD2
& 0.624
& \underline{0.9672} $\pm$ .0028
& 0.9583 $\pm$ .0003
& \textbf{0.0049} $\pm$ .0005 \\

rCM
& \underline{0.655}
& 0.9527 $\pm$ .0050
& 0.9552 $\pm$ .0023
& 0.0085 $\pm$ .0004 \\

AnyFlow
& 0.603
& \textbf{0.9756} $\pm$ .0008
& \textbf{0.9656} $\pm$ .0008
& 0.0077 $\pm$ .0004 \\

\midrule

\rowcolor{bridgewarmbg}
\textcolor{bridgewarm}{\textbf{SMD+}}
& \textbf{0.686}
& 0.9626 $\pm$ .0018
& \underline{0.9597} $\pm$ .0008
& 0.0070 $\pm$ .0002 \\

\rowcolor{bridgewarmbg}
\textcolor{bridgewarm}{\textbf{DMD+}}
& 0.641
& 0.9584 $\pm$ .0007
& 0.9548 $\pm$ .0022
& 0.0232 $\pm$ .0009 \\

\rowcolor{bridgewarmbg}
\textcolor{bridgewarm}{\textbf{DMD2+}}
& 0.630
& 0.9607 $\pm$ .0020
& 0.9577 $\pm$ .0005
& 0.0088 $\pm$ .0004 \\

\bottomrule
\end{tabular*}
\vspace{-4mm}
\end{table}

\begin{figure}[t]
    \centering
    \includegraphics[width=\linewidth]{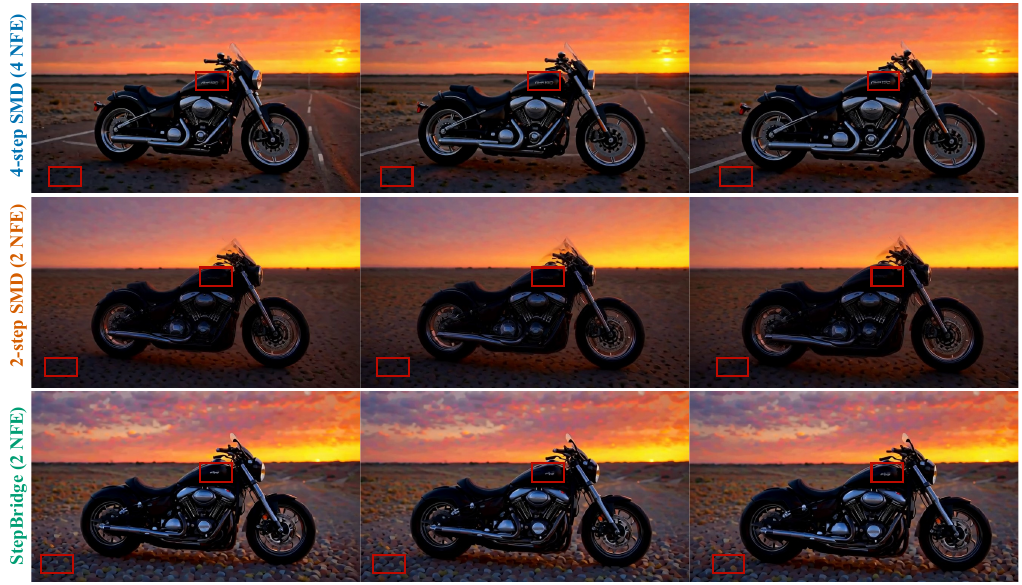}
    \vspace{-2mm}
    \caption{Qualitative comparison of four-step SMD, two-step SMD, and two-step StepBridge. Red boxes mark local regions for comparison.}
    \label{fig:qualitative_comparison}
    \vspace{-5mm}
\end{figure}

These gains take complementary forms across the three objectives. SMD + StepBridge improves Quality from $82.82$ to $84.60$ and Semantic from $73.84$ to $77.43$, while also achieving stronger subject and background consistency. DMD + StepBridge improves Quality by $0.98$ and Semantic by $1.32$ points, while increasing Dynamic Degree from $0.7500$ to $0.7963$. For DMD2, the most evident improvements appear in Semantic ($77.94\rightarrow79.44$) and Aesthetic Quality ($0.6305\rightarrow0.6413$), which contribute to its higher Total score. These distinct gains illustrate how endpoint anchoring complements the strengths of different two-step students. The paired examples in Fig.~\ref{fig:teaser} provide a visual view of this improvement across SMD, DMD, and DMD2. Fig.~\ref{fig:qualitative_comparison} further compares four-step SMD, its original two-step student, and two-step StepBridge. The highlighted motorcycle regions make differences in fine structure and appearance clearly visible, demonstrating how the anchored student preserves details that tend to degrade under aggressive step compression.

Table~\ref{tab:cross_seed_diversity} complements the quality comparison with cross-seed diversity and temporal measurements. StepBridge increases LPIPS for all three base methods. The largest increase occurs for SMD, whose subject and background consistency also improve to $0.9626$ and $0.9597$, respectively. DMD + StepBridge likewise improves both consistency measures while increasing cross-seed variation. The DMD2 variant attains higher LPIPS with comparable spatial consistency. The DMD- and DMD2-based variants reflect the temporal characteristics of their respective training objectives. Overall, the results show that the distributional gains need not come at the expense of sample diversity. In addition, rCM itself has relatively good diversity, whereas AnyFlow, despite its strong two-step inference quality, sacrifices diversity.

\subsection{Generalization Across Distillation Paradigms}
StepBridge is designed as an additional training signal rather than a replacement for the base distillation objective. The three matched comparisons in Table~\ref{tab:main_quality} support this design: SMD, DMD, and DMD2 all benefit from endpoint anchoring while retaining their respective parameterizations and two-step inference paths. The improvement in DMD is especially notable because its original objective already performs distribution matching, suggesting that the frozen four-step anchor provides useful guidance beyond the original matching target.

\begin{figure*}[t]
    \centering
    \includegraphics[width=\textwidth]{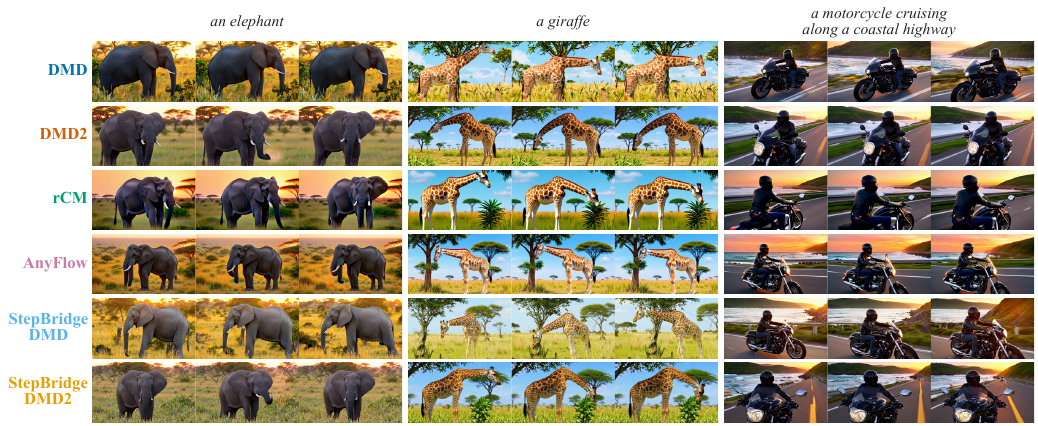}
    \vspace{-4mm}
    \caption{Qualitative comparison across DMD, DMD2, rCM, and AnyFlow on three prompts, with StepBridge-enhanced DMD and DMD2.}
    \label{fig:qualitative_cross_paradigm}
    \vspace{-4mm}
\end{figure*}

Fig.~\ref{fig:qualitative_cross_paradigm} extends the comparison to three prompts spanning animals and vehicle motion. Each column fixes the prompt, and each row presents a different distillation method. The StepBridge-enhanced DMD and DMD2 rows exhibit coherent subjects and scene details across the sampled frames; the rCM and AnyFlow results provide additional two-step reference points. These visual comparisons complement the aggregate gains and highlight the versatility of the anchoring strategy.

\subsection{Ablation and Gradient Analysis}
\label{sec:ablations}
Table~\ref{tab:ablation_objectives} reports the contribution of each component to the SMD-based student. OPD alone achieves a VBench Total of $78.25$, while Anchor-DMD alone reaches $82.40$. Directly combining the two objectives instead reduces the score to $81.04$, indicating a degree of conflict between trajectory-level and distribution-level supervision. Introducing adaptive gradient scaling and gradient coordination further improves performance, suggesting that these mechanisms help alleviate such conflicts. The full StepBridge achieves $83.17$, yielding an additional gain of $0.40$ points over the point-velocity supervision variant \cite{zhang2026smd}. Meanwhile, the Quality score improves from $79.97$ to $84.60$. Semantic reaches its highest score of $78.01$ with point-velocity supervision. Overall, these results demonstrate that the performance gains stem from the synergy among distribution anchoring, gradient coordination, and segment-wise OPD. Additional ablation settings and diagnostic analyses are provided in Appendix~\suppref{sec:supp_ablations}{C}.

\providecommand{\gc}{\textcolor{green!60!black}{\checkmark}}

\begin{table}[t]
\centering
\caption{
Ablation of StepBridge objectives and gradient coordination.
O.(OPD); D.(DMD);
As.G.(Adaptive gradient scaling); As.P.(Asymmetric projection);
Int.V.(Interval-averaged velocity supervision).
}
\vspace{-2mm}
\label{tab:ablation_objectives}
\footnotesize
\renewcommand{\arraystretch}{1.05}
\setlength{\tabcolsep}{1.5pt}
\begin{tabular*}{\columnwidth}{@{\extracolsep{\fill}}lcccccccc@{}}
\toprule

\textbf{Variant}
& \textbf{O.}
& \textbf{D.}
& \textbf{As.G.}
& \textbf{As.P.}
& \textbf{Int.V.}
& \textbf{Total} $\uparrow$
& \textbf{Qual.} $\uparrow$
& \textbf{Sem.} $\uparrow$ \\
\midrule

OPD only
& \gc & - & - & - & -
& \textit{78.25} & \textit{79.97} & \textit{71.35} \\

Anchor-DMD
& - & \gc & - & - & -
& 82.40 & 83.84 & 76.60 \\

Joint objectives
& \gc & \gc & - & - & -
& 81.04 & 82.96 & 73.33 \\

+ Adaptive scaling
& \gc & \gc & \gc & - & -
& 82.59 & 83.75 & \underline{77.94} \\

Point-velocity sup.
& \gc & \gc & \gc & \gc & -
& \underline{82.77} & \underline{83.96} & \textbf{78.01} \\

\textbf{Full StepBridge}
& \gc & \gc & \gc & \gc & \gc
& \textbf{83.17} & \textbf{84.60} & 77.43 \\

\bottomrule
\end{tabular*}
\vspace{-4mm}
\end{table}

\begin{figure}[t]
    \centering
    \includegraphics[width=0.9\linewidth]{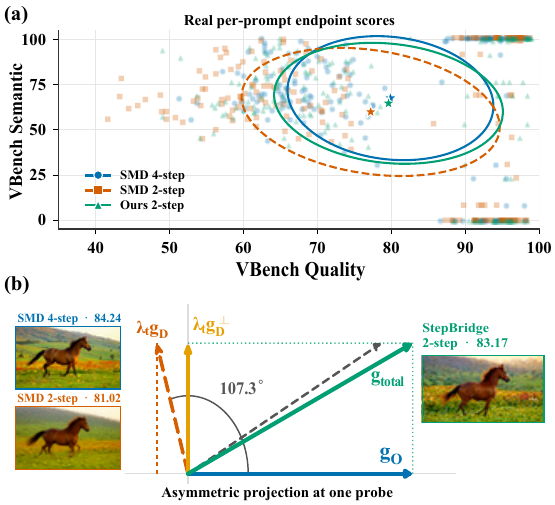}
    \vspace{-2mm}
    \caption{Quality and gradient geometry. (a) VBench Quality--Semantic scores for SMD-4, SMD-2, and StepBridge-2. (b) Training gradient geometry, showing the $107.3^\circ$ angle, projected DMD component, and combined update.}
    \label{fig:gradient_analysis}
    \vspace{-3mm}
\end{figure}

Fig.~\ref{fig:gradient_analysis}(a) offers a complementary, prompt-level view of the quality gains. The Quality--Semantic distribution of StepBridge moves toward that of four-step SMD and away from the more compressed two-step baseline. Fig.~\ref{fig:gradient_analysis}(b) connects this outcome to the optimization geometry: at the illustrated training probe, the OPD and DMD gradients form a $107.3^\circ$ angle. Asymmetric projection removes the component of the auxiliary DMD gradient that opposes OPD, preserving the primary trajectory direction while incorporating the remaining distributional signal.

\begin{figure}[t]
    \centering
    \includegraphics[width=0.9\linewidth]{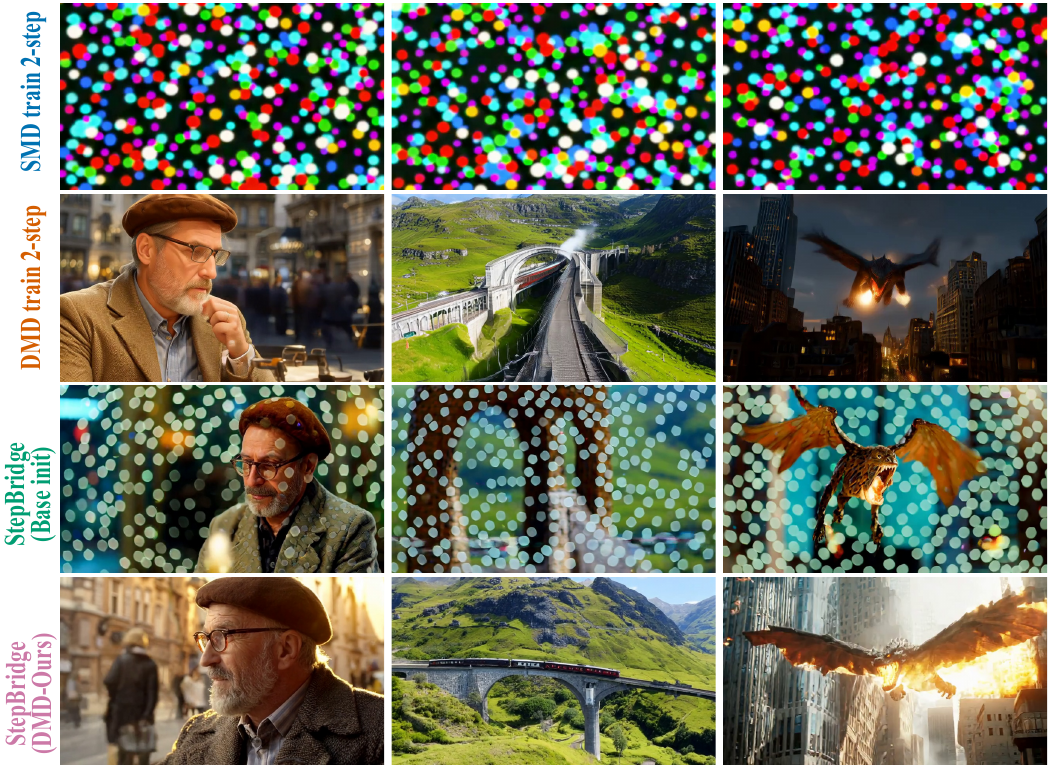}
    \caption{Qualitative comparison of two-step video training methods; direct two-step training exhibits certain failure modes.}
    \label{fig:stepbridge_visual_analysis}
    \vspace{-4mm}
\end{figure}

Fig.~\ref{fig:stepbridge_visual_analysis} examines the visual effects of the training strategy through three additional examples. In addition to the two-step students trained with SMD and DMD, it also shows StepBridge with base initialization (i.e., without any few-step model initialization) and the final DMD-enhanced StepBridge model. We find that these models trained directly for two steps all suffer from certain training failure issues. The comparison reveals how the final anchored training produces more recognizable subject structures and better-resolved scenes than the base-initialized variant, complementing the objective-level ablation with direct visual evidence.

\subsection{Inference Efficiency}
\label{sec:inference_efficiency}
StepBridge changes the training objective rather than the deployed generator. As summarized in Table~\ref{tab:inference_efficiency}, all StepBridge-enhanced two-step models retain two DiT evaluations, approximately 1.84s latency, and 18GB peak memory, matching their base students. By comparison, the four-step SMD reference uses four DiT evaluations and 3.78s, so two-step sampling roughly halves the latency under the measured setting. The original multi-step teacher requires 100 DiT evaluations and 95.0s. Since the bridge generator, Pivot decoder, and score networks are required only during training, the above improvements are obtained without additional inference-time modules. Note that rCM internally employs memory optimization, which is why it consumes less GPU memory~\cite{zheng2026rcm}.

\begin{table}[t]
\centering
\caption{
Inference cost under the same settings.
}
\vspace{-2mm}
\label{tab:inference_efficiency}
\footnotesize
\setlength{\tabcolsep}{2.2pt}
\renewcommand{\arraystretch}{0.9}
\begin{tabular*}{\columnwidth}{@{\extracolsep{\fill}}lccccc@{}}
\toprule
\textbf{Method}
& \textbf{Steps}
& \textbf{DiT Ev.}
& \textbf{Lat. (s)} $\downarrow$
& \textbf{Mem. (GB)} $\downarrow$
& \textbf{Total} $\uparrow$ \\
\midrule
Wan2.1 (1.3B) & 50 & 100 & 95.0 & 40.28 & 83.38 \\
SMD-4 (Bridge)        & 4  & 4   & 3.78 & 20.97 & 84.24 \\
DMD-4                 & 4  & 4   & 3.27 & 20.69 & 83.72 \\
rCM-4                 & 4  & 4   & 3.39 & 9.75  & 84.40 \\
AnyFlow-4             & 4  & 4   & 4.00 & 20.64 & 84.31 \\
\midrule
SMD     & 2 & 2 & 1.88 & 20.97 & 81.02 \\
DMD     & 2 & 2 & 1.64 & 20.69 & 82.74 \\
DMD2    & 2 & 2 & 1.85 & 20.77 & 83.13 \\
rCM     & 2 & 2 & 1.69 & 9.75  & 83.51 \\
AnyFlow & 2 & 2 & 2.00 & 20.64 & 83.64 \\
\midrule
SMD + StepBridge   & 2 & 2 & 1.84 & 18.36 & 83.17 \\
DMD + StepBridge   & 2 & 2 & 1.84 & 18.43 & 83.78 \\
DMD2 + StepBridge  & 2 & 2 & 1.84 & 18.43 & 83.31 \\
\bottomrule
\end{tabular*}
    \vspace{-3mm}
\end{table}

\section{Discussion}

StepBridge combines trajectory-level and distribution-level supervision, enabling the student to learn coherent generation dynamics while aligning with a stronger reference distribution. Simply combining these objectives is insufficient, as their gradients may interfere during optimization. Adaptive gradient scaling and asymmetric projection coordinate their contributions, while interval-velocity supervision improves local trajectory learning. Qualitative results further demonstrate gains in visual fidelity and fine-grained details. Improvements across SMD, DMD, and DMD2 suggest that endpoint anchoring complements different distillation objectives, although gains vary across methods and metrics. Thus, StepBridge augments rather than replaces existing distillation objectives through coordinated endpoint and trajectory supervision. Despite additional training overhead, the original inference architecture and computational cost remain unchanged.

\section{Conclusion}

We proposed StepBridge, a framework that enhances few-step diffusion distillation through complementary trajectory supervision and endpoint distribution anchoring. A frozen pre-distilled generator initializes the student and provides a distributional reference, while a separate multi-step teacher supervises student-induced trajectories. Combined with gradient coordination, this design transfers higher-step distributional knowledge to few-step students. Experiments demonstrate consistent improvements across trajectory-based and distribution-based distillation methods without additional inference cost. Ablation results further highlight the importance of coordinating endpoint matching with trajectory supervision for improving generation quality under limited sampling budgets.

\section*{Acknowledgements}
The code of this work is available at \url{https://github.com/PixCtrol/StepBridge}, the project page at \url{https://pixctrol.github.io/StepBridge}, and the model weights at \url{https://huggingface.co/VisualGenMi/StepBridge-2step-LoRA}. The authors confirm that these resources are provided solely for non-commercial academic research and are not intended for any commercial use.

\section*{LLM Usage Statement}
An LLM-based assistant was used during manuscript preparation for language editing, organization, and LaTeX formatting. The authors reviewed and revised the suggested text and take responsibility for the paper's technical content, methods, experiments, and reported results.

{
    \small
    \bibliographystyle{ieeenat_fullname}
    \bibliography{main}
}

\ifincludesupplement

\clearpage
\onecolumn

\setcounter{page}{1}
\setcounter{section}{0}
\setcounter{subsection}{0}
\setcounter{table}{0}
\setcounter{figure}{0}
\setcounter{equation}{0}

\renewcommand{\thesection}{\Alph{section}}
\renewcommand{\thesubsection}{\thesection.\arabic{subsection}}

\renewcommand{\thetable}{S\arabic{table}}
\renewcommand{\thefigure}{S\arabic{figure}}
\renewcommand{\theequation}{S\arabic{equation}}

\renewcommand{\theHsection}{supp.\Alph{section}}
\renewcommand{\theHsubsection}{\theHsection.\arabic{subsection}}
\renewcommand{\theHtable}{supp.\arabic{table}}
\renewcommand{\theHfigure}{supp.\arabic{figure}}
\renewcommand{\theHequation}{supp.\arabic{equation}}

\pagestyle{plain}
\thispagestyle{plain}

\begin{center}
    {\LARGE\bfseries
    Unifying Trajectory and Distribution Supervision for
    Efficient Two-Step Diffusion Generation
    \par}

    \vspace{0.8em}

    {\Large\bfseries Supplementary Material\par}
\end{center}

\vspace{1.5em}

\begin{center}
    {\large\bfseries Contents\par}
\end{center}

\vspace{0.6em}

\makeatletter
\begingroup

\setcounter{tocdepth}{2}
\setlength{\parindent}{0pt}
\setlength{\parskip}{0pt}

\normalsize

\renewcommand{\@pnumwidth}{2em}
\renewcommand{\@tocrmarg}{3em}
\renewcommand{\@dotsep}{2.5}

\renewcommand{\l@section}[2]{%
    \addvspace{0.8em}%
    \@dottedtocline{1}{0em}{2em}%
        {\bfseries #1}{\bfseries #2}%
}

\renewcommand{\l@subsection}[2]{%
    \@dottedtocline{2}{2em}{3em}{#1}{#2}%
}

\hypersetup{linkcolor=black}
\@starttoc{stoc}

\endgroup

\let\supp@originaladdcontentsline\addcontentsline

\renewcommand{\addcontentsline}[3]{%
    \def\supp@currentext{#1}%
    \def\supp@tocext{toc}%
    \ifx\supp@currentext\supp@tocext
        \supp@originaladdcontentsline{stoc}{#2}{#3}%
    \else
        \supp@originaladdcontentsline{#1}{#2}{#3}%
    \fi
}

\makeatother

\vfill
\twocolumn


\begin{bibunit}[ieeenat_fullname]
\makeatletter
\let\supp@natlinkstart\hyper@natlinkstart
\let\supp@natlinkbreak\hyper@natlinkbreak
\let\supp@natanchorstart\hyper@natanchorstart
\def\hyper@natlinkstart#1{\supp@natlinkstart{supp.#1}}
\def\hyper@natlinkbreak#1#2{\supp@natlinkbreak{#1}{supp.#2}}
\def\hyper@natanchorstart#1{\supp@natanchorstart{supp.#1}}
\@ifpackageloaded{backref}{%
    \backrefsetup{enable=false}%
    \def\BR@backref#1{\par}%
}{}
\makeatother


\providecommand{\pmstd}[1]{{\scriptsize$\pm#1$}}
\providecommand{\gc}{\textcolor{green!60!black}{\checkmark}}
\definecolor{suppbestbg}{RGB}{252,228,236}
\definecolor{suppsecondbg}{RGB}{228,236,252}
\newcommand{\suppbest}[1]{\cellcolor{suppbestbg}\textbf{#1}}
\newcommand{\suppsecond}[1]{\cellcolor{suppsecondbg}\textbf{#1}}

\section{Method and Implementation Details}
\label{sec:supp_method}
\label{sec:method_supplement}

This section provides the mathematical formulation and implementation
details of StepBridge, complementing the method presented in
Sec.~\ref{sec:method}.
We elaborate on the boundary-preserving proxy trajectory,
interval-averaged velocity supervision, anchored distribution matching,
and gradient coordination.
We further describe how these complementary training signals are
integrated while preserving the original student sampling procedure.

\subsection{Segment-wise Trajectory Supervision}
\label{sec:supp_pivot}

\paragraph{Boundary-preserving proxy trajectory.}
Consider a student sampling schedule
$\mathcal{S}_S=\{\sigma_0,\ldots,\sigma_N\}$,
where $\sigma_0>\sigma_1>\cdots>\sigma_N=0$.
For the $i$-th sampling segment, define
\begin{equation}
    \Delta\sigma_i=\sigma_{i+1}-\sigma_i<0,
    \qquad
    v_i=v_{\theta}(x_i,\sigma_i,c).
\end{equation}
The base student predicts a single velocity $v_i$ for the
entire interval, yielding the Euler transition
$x_{i+1}=x_i+\Delta\sigma_i v_i$.

To introduce richer trajectory supervision within this coarse
interval, we build on the training-only Pivot representation of
SMD~\cite{zhang2026smd}. The Pivot decoder $P_{\omega}$ maps
an intermediate student representation $h_i$ to a collection
of residual coefficients:
\begin{equation}
    \{b_{i,k}\}_{k=1}^{K}=P_{\omega}(h_i).
\end{equation}
Using a normalized segment coordinate $\alpha\in[0,1]$,
the proxy trajectory in Eq.~\eqref{eq:pivot_proxy} is
expressed as
\begin{equation}
    \begin{aligned}
        \hat{x}_i(\alpha)
        &=x_i+\alpha\Delta\sigma_i v_i+q_i(\alpha),\\
        q_i(\alpha)
        &=\Delta\sigma_i
          \sum_{k=1}^{K}b_{i,k}\phi_k(\alpha),
    \end{aligned}
\end{equation}
where the residual basis functions satisfy
$\phi_k(0)=\phi_k(1)=0$.

The corresponding noise level is parameterized by
$\sigma(\alpha)=\sigma_i+\alpha\Delta\sigma_i$.
Applying the chain rule gives the instantaneous velocity
along the proxy trajectory:
\begin{equation}
    \begin{aligned}
        \hat{v}_i(\alpha)
        &=\frac{d\hat{x}_i(\alpha)}{d\sigma(\alpha)}\\
        &=\frac{1}{\Delta\sigma_i}
          \frac{d\hat{x}_i(\alpha)}{d\alpha}\\
        &=v_i+\sum_{k=1}^{K}b_{i,k}\phi'_k(\alpha).
    \end{aligned}
    \label{eq:supp_proxy_velocity}
\end{equation}

A polynomial basis satisfying the boundary constraints
is given by
\begin{equation}
    \phi_k(\alpha)
    =\alpha(1-\alpha)(2\alpha-1)^{k-1}.
    \label{eq:supp_taylor_basis}
\end{equation}
For $k\geq2$, its derivative is
\begin{equation}
    \begin{aligned}
        \phi'_k(\alpha)
        ={}&(1-2\alpha)(2\alpha-1)^{k-1}\\
        &+2(k-1)\alpha(1-\alpha)
          (2\alpha-1)^{k-2},
    \end{aligned}
\end{equation}
and $\phi'_1(\alpha)=1-2\alpha$.

This construction provides two useful properties.
First, the residual trajectory vanishes at both segment
boundaries, giving
\begin{equation}
    \begin{aligned}
        \hat{x}_i(0)&=x_i,\\
        \hat{x}_i(1)&=x_i+\Delta\sigma_i v_i.
    \end{aligned}
    \label{eq:supp_proxy_boundary}
\end{equation}
Second, integrating the proxy velocity over the complete
normalized segment yields
\begin{equation}
    \begin{aligned}
        \int_0^1\hat{v}_i(\alpha)\,d\alpha
        &=v_i+\sum_{k=1}^{K}b_{i,k}
          \bigl[\phi_k(1)-\phi_k(0)\bigr]\\
        &=v_i.
    \end{aligned}
    \label{eq:supp_zero_integral}
\end{equation}

Consequently, the Pivot introduces expressive intermediate
trajectory variations while preserving the displacement
of the original Euler transition.
This separates the representation used for training
supervision from the transition used during inference,
allowing the student to receive fine-grained trajectory
guidance without introducing additional sampling steps.

\paragraph{Interval-averaged student velocity.}
\label{sec:supp_windowed_opd}

Point-wise supervision matches the instantaneous velocity
at individual trajectory locations.
StepBridge instead supervises the average velocity over
finite subintervals, providing direct guidance on the
displacement accumulated within a sampling window.

For a normalized window $[\alpha,\alpha+w]$, where
$w>0$ and $0\leq\alpha\leq1-w$, the average student
velocity is
\begin{equation}
    \begin{aligned}
        \bar{v}_{S,i}(\alpha,w)
        &=\frac{1}{w}
          \int_{\alpha}^{\alpha+w}
          \hat{v}_i(u)\,du\\
        &=\frac{
          \hat{x}_i(\alpha+w)-\hat{x}_i(\alpha)}
          {w\Delta\sigma_i}.
    \end{aligned}
    \label{eq:supp_student_window}
\end{equation}

Substituting the residual representation gives the
analytic form
\begin{equation}
    \begin{aligned}
        \bar{v}_{S,i}(\alpha,w)
        =v_i+\sum_{k=1}^{K}b_{i,k}
        \frac{
        \phi_k(\alpha+w)-\phi_k(\alpha)}
        {w}.
    \end{aligned}
    \label{eq:supp_analytic_window}
\end{equation}
The window velocity is therefore computed directly from
the student velocity and Pivot coefficients, without
additional student evaluations or numerical integration.

For differentiable basis functions, the point-wise
velocity is recovered in the infinitesimal-window limit:
\begin{equation}
    \lim_{w\rightarrow0}
    \bar{v}_{S,i}(\alpha,w)
    =\hat{v}_i(\alpha).
    \label{eq:supp_point_limit}
\end{equation}
The proposed interval formulation thus extends point-wise
velocity matching to finite trajectory intervals while
retaining the same underlying proxy representation.

\paragraph{Teacher-guided midpoint target.}
To construct a teacher target corresponding to the
student's interval-averaged velocity, we initialize
a local teacher transition from the student-induced
left endpoint:
\begin{equation}
    \begin{aligned}
        x_{\alpha}
        &=\operatorname{sg}
          \bigl(\hat{x}_i(\alpha)\bigr),\\
        \sigma_{\alpha}
        &=\sigma_i+\alpha\Delta\sigma_i,
    \end{aligned}
\end{equation}
where $\operatorname{sg}(\cdot)$ denotes the stop-gradient
operator.

Let
\begin{equation}
    \alpha_m=\alpha+\frac{w}{2},
    \qquad
    \sigma_m=\sigma_i+\alpha_m\Delta\sigma_i
\end{equation}
denote the midpoint of the query window.
The frozen teacher $T_{\psi}$ first predicts the local
velocity at $(x_{\alpha},\sigma_{\alpha})$.
A half-window Euler transition then constructs the
teacher-guided midpoint state:
\begin{equation}
    \begin{aligned}
        x^T_{i,m}
        &=x_{\alpha}
          +(\sigma_m-\sigma_{\alpha})
          T_{\psi}(x_{\alpha},\sigma_{\alpha},c)\\
        &=x_{\alpha}
          +\frac{w\Delta\sigma_i}{2}
          T_{\psi}(x_{\alpha},\sigma_{\alpha},c).
    \end{aligned}
    \label{eq:supp_midpoint_state}
\end{equation}

The interval teacher target is obtained by querying the
teacher at this midpoint:
\begin{equation}
    \bar{v}_{T,i}(\alpha,w)
    =
    \operatorname{sg}\!\left(
        T_{\psi}(x^T_{i,m},\sigma_m,c)
    \right).
    \label{eq:supp_midpoint_teacher}
\end{equation}

This construction approximates the teacher's average
velocity over the query window through a local midpoint
evaluation.
Under a sufficiently smooth teacher velocity field,
the corresponding displacement approximation is
second-order accurate over the local interval.

Unlike supervision using externally generated teacher
trajectories, the midpoint construction starts directly
from the student's current proxy trajectory.
The resulting target therefore provides teacher guidance
at states induced by the student itself, preserving
the on-policy nature of the training objective.

By matching finite-interval velocities, StepBridge
supervises the accumulated displacement within each
query window.
This provides trajectory-level guidance that is directly
compatible with the finite transitions of two-step
generation.

\subsection{OPD Objective and Segment Execution}
\label{sec:supp_teacher}

\paragraph{Robust velocity regression.}
Following on-policy distillation, teacher targets are constructed
at student-induced states~\cite{li2026diffusionopd,zhang2026smd}.
Given the student and teacher window velocities,
we use the following normalized regression distance:
\begin{equation}
    d_{\beta}(u,v)
    =
    \left(
        \frac{\|u-v\|_2^2}{D}
        +\varepsilon
    \right)^{\beta/2},
    \label{eq:supp_robust_distance}
\end{equation}
where $D$ is the number of non-batch elements,
$\varepsilon>0$ is a numerical stabilizer, and
$\beta>0$ controls the regression penalty.

For $\beta=2$, this expression reduces to a normalized
squared-error objective up to an additive constant.
Values $0<\beta<2$ provide a subquadratic penalty
that reduces the influence of large velocity discrepancies.

For each segment $i$, we sample $M$ valid query windows
$\{(\alpha_j,w_j)\}_{j=1}^{M}$ satisfying
$0<w_j\leq1$ and $0\leq\alpha_j\leq1-w_j$.
The segment-wise OPD objective is
\begin{equation}
    \begin{aligned}
        \mathcal{L}_{\mathrm{OPD}}^{(i)}
        =\frac{1}{M}\sum_{j=1}^{M}
        d_{\beta}\bigl(
        &\bar{v}_{S,i}(\alpha_j,w_j),\\
        &\bar{v}_{T,i}(\alpha_j,w_j)
        \bigr).
    \end{aligned}
    \label{eq:supp_opd_objective}
\end{equation}
This is the explicit windowed formulation of
Eq.~\eqref{eq:teacher_queries}.
Gradients propagate through the student velocity and
Pivot coefficients, while the teacher predictions
remain detached.

Throughout the following derivations,
$\mathcal{L}_{\mathrm{OPD}}$ denotes the imitation
objective associated with the active student segment.

\paragraph{Segment-wise on-policy execution.}
The OPD trajectory follows the student's original
Euler sampling procedure.
After processing segment $i$, the next segment
receives the detached student endpoint:
\begin{equation}
    x_{i+1}
    =
    \operatorname{sg}\!\left(
        x_i+\Delta\sigma_i
        v_{\theta}(x_i,\sigma_i,c)
    \right).
    \label{eq:supp_segment_endpoint}
\end{equation}

By Eq.~\eqref{eq:supp_proxy_boundary}, this transition
coincides exactly with the final state of the Pivot
proxy trajectory.
The teacher-guided intermediate states enrich the
supervision within each segment, while the subsequent
segments continue from the student's actual Euler
endpoints.

Detaching the segment boundary separates the
computation graphs of successive transitions.
This enables local on-policy optimization without
backpropagating the OPD objective through the entire
sampling trajectory.

The Pivot decoder is optimized jointly with the
student through $\mathcal{L}_{\mathrm{OPD}}$.
Its role is to provide expressive intermediate
trajectory representations during training.
Both the distribution-matching rollout and the
inference rollout directly follow the base student's
sampling procedure.

\subsection{Reference and Student Endpoint Distributions}
\label{sec:supp_score_training}

\paragraph{Frozen higher-step reference.}
The anchored distribution objective operates on the
endpoint distributions of the reference generator
and the student, following the distribution-level perspective
of DMD and DMD2~\cite{yin2024dmd,yin2024dmd2}.
Let $G_A$ denote the frozen higher-step reference
with its native sampling schedule $\mathcal{S}_A$.
Its generated endpoint is
\begin{equation}
    x_A=G_A(z_A,c;\mathcal{S}_A),
    \qquad
    z_A\sim\mathcal{N}(0,I).
\end{equation}
The resulting conditional distribution is denoted
by $p_A(x_0\mid c)$.

In the principal two-step setting, the reference
is a pretrained four-step generator that serves
two complementary purposes: initializing the
student and defining the target endpoint distribution
for anchored matching.

For an Euler-based reference generator, its native
transitions take the form
\begin{equation}
    \begin{aligned}
        x_A^{(k+1)}
        =x_A^{(k)}
        &+(\sigma_{k+1}^{A}-\sigma_k^{A})\\
        &\cdot v_A(x_A^{(k)},\sigma_k^{A},c).
    \end{aligned}
    \label{eq:supp_reference_euler}
\end{equation}

The anchoring objective is defined directly over
generated endpoints and consequently accommodates
the native sampling procedure of each reference
generator, including alternative transition
parameterizations.
The reference and student schedules are independent,
allowing the higher-step reference to transfer its
endpoint distribution to the compressed student.

\paragraph{Online student endpoint distribution.}
The fake estimator is trained on samples generated
by the current student:
\begin{equation}
    \begin{aligned}
        x_S
        &=\operatorname{sg}\!\left(
            G_{\theta}(z_F,c;\mathcal{S}_S)
          \right),\\
        z_F&\sim\mathcal{N}(0,I).
    \end{aligned}
    \label{eq:supp_fake_sampling}
\end{equation}
These samples follow the evolving student
distribution $p_{\theta}(x_0\mid c)$.

The reference and student endpoints are generated
using independent noise realizations.
Consequently, the anchored objective matches
conditional endpoint distributions rather than
requiring sample-wise correspondence between
reference and student trajectories.

\paragraph{Rectified-flow estimator training.}
Two auxiliary flow estimators, $v_{\phi_A}$ and
$v_{\phi_F}$, are trained to represent the reference
and student distributions, respectively.

For an endpoint $x_0\sim p(x_0\mid c)$, we construct
the rectified-flow interpolation~\cite{lipman2023flowmatching,liu2023rectifiedflow}
\begin{equation}
    x_{\sigma}=(1-\sigma)x_0+\sigma\epsilon,
    \qquad
    \epsilon\sim\mathcal{N}(0,I),
\end{equation}
with the corresponding velocity target
\begin{equation}
    v^*=\frac{dx_{\sigma}}{d\sigma}
       =\epsilon-x_0.
\end{equation}

The common flow regression objective is
\begin{equation}
    \begin{aligned}
        \mathcal{L}_{\mathrm{critic}}(\phi;p)
        =
        \mathbb{E}_{x_0,\sigma,\epsilon}
        \Big[
        &\big\|
        v_{\phi}(x_{\sigma},\sigma,c)\\
        &-(\epsilon-x_0)
        \big\|_2^2
        \Big],
    \end{aligned}
    \label{eq:supp_critic_loss}
\end{equation}
where $x_0\sim p(x_0\mid c)$.

The anchor and fake estimator objectives are
therefore given by
\begin{equation}
    \begin{aligned}
        \mathcal{L}_A
        &=\mathcal{L}_{\mathrm{critic}}
          (\phi_A;p_A),\\
        \mathcal{L}_F
        &=\mathcal{L}_{\mathrm{critic}}
          (\phi_F;p_{\theta}).
    \end{aligned}
    \label{eq:supp_anchor_fake_losses}
\end{equation}
These correspond to the auxiliary objectives
in Eq.~\eqref{eq:anchor_fake_objective}.

The anchor estimator learns the stationary
endpoint distribution of the frozen reference,
while the fake estimator tracks the evolving
student distribution.
Their complementary roles establish a fixed
distributional target and an online estimate
of the student's current generation behavior.
Both estimators are optimized independently
of the student parameters.

\subsection{Anchored DMD Pseudo-Gradient}
\label{sec:supp_dmd_sampling}

\paragraph{Differentiable student endpoint.}
For the anchored distribution update, a separate
student rollout generates
\begin{equation}
    y=G_{\theta}(z_D,c;\mathcal{S}_S),
    \qquad
    z_D\sim\mathcal{N}(0,I).
\end{equation}
This rollout is independent of the active OPD segment
and the detached samples used to train the fake
estimator.

We perturb the generated endpoint using the same
rectified-flow interpolation:
\begin{equation}
    y_{\sigma}=(1-\sigma)y+\sigma\epsilon.
\end{equation}
Both flow estimators are queried at the same
noisy endpoint, noise level, and conditioning prompt.
This provides a directly comparable estimate of
the reference and student distributions at the
same perturbed location.

\paragraph{From flow velocity to denoised prediction.}
Under the rectified-flow parameterization,
the clean endpoint satisfies
\begin{equation}
    x_0=x_{\sigma}-\sigma v^*.
\end{equation}
Accordingly, the denoised predictions of the two
flow estimators are
\begin{equation}
    \hat{x}_{0,j}
    =
    y_{\sigma}
    -\sigma v_{\phi_j}(y_{\sigma},\sigma,c),
    \qquad j\in\{A,F\}.
    \label{eq:supp_denoised_prediction}
\end{equation}

To clarify the connection with score-based
distribution matching, let $p_{j,\sigma}$ denote
the noisy marginal induced by endpoint distribution
$p_j$, with $p_F=p_{\theta}$.
For $0<\sigma<1$, its conditional score is
\begin{equation}
    \begin{aligned}
        s_j(x_{\sigma},\sigma,c)
        &=
        \nabla_{x_{\sigma}}
        \log p_{j,\sigma}(x_{\sigma}\mid c)\\
        &=
        -\frac{
        x_{\sigma}
        -(1-\sigma)
        \mathbb{E}_j[x_0\mid x_{\sigma},c]}
        {\sigma^2}.
    \end{aligned}
    \label{eq:supp_score_identity}
\end{equation}

At the optimum of the squared flow regression
objective, the denoised prediction recovers the
conditional endpoint expectation:
\begin{equation}
    \hat{x}_{0,j}
    =
    \mathbb{E}_j[x_0\mid x_{\sigma},c].
\end{equation}
Using the learned denoised predictions as estimates
of these conditional expectations gives
\begin{equation}
    \hat{s}_j
    =
    \frac{(1-\sigma)\hat{x}_{0,j}-y_{\sigma}}
         {\sigma^2}.
\end{equation}

Since both estimators are evaluated at the same
noisy endpoint, their score difference becomes
\begin{equation}
    \hat{s}_F-\hat{s}_A
    =
    \frac{1-\sigma}{\sigma^2}
    \left(
        \hat{x}_{0,F}-\hat{x}_{0,A}
    \right).
    \label{eq:supp_score_difference}
\end{equation}

This relation establishes the connection between
the denoised prediction difference and the
distribution-matching score difference.
In particular, the fake-minus-anchor prediction
direction corresponds to the fake-minus-anchor
score direction up to a positive noise-dependent
scaling factor.

\paragraph{Distribution-matching direction.}
The distribution-matching objective can be understood
through the reverse KL divergence between the noisy
student and anchor marginals, following the score-difference
formulation of DMD~\cite{yin2024dmd,yin2024dmd2}:
\begin{equation}
    \mathcal{D}_{\sigma}
    =
    D_{\mathrm{KL}}\!\left(
        p_{\theta,\sigma}
        \,\|\,p_{A,\sigma}
    \right).
\end{equation}
Under the reparameterized student rollout, its
parameter gradient takes the form
\begin{equation}
    \begin{aligned}
        \nabla_{\theta}\mathcal{D}_{\sigma}
        =
        \mathbb{E}_{z_D,\epsilon}
        \Big[
        &(1-\sigma)J_{\theta}(y)^{\top}\\
        &\cdot(s_F-s_A)
        \Big],
    \end{aligned}
    \label{eq:supp_kl_gradient}
\end{equation}
where $J_{\theta}(y)=\partial y/\partial\theta$
denotes the Jacobian of the student endpoint.

Combining Eq.~\eqref{eq:supp_score_difference}
with Eq.~\eqref{eq:supp_kl_gradient} motivates
the use of the denoised prediction difference
as a distribution-level optimization signal.
StepBridge adopts the normalized DMD-style
pseudo-gradient in Eq.~\eqref{eq:dmd_pseudogradient}
to implement this correction.

\paragraph{Per-sample normalization and surrogate loss.}
To control the magnitude of the distribution-matching
signal, we normalize the prediction gap using the
mean absolute discrepancy between the generated
endpoint and the anchor prediction:
\begin{equation}
    \nu(y)
    =
    \max\left(
        \frac{1}{D}
        \sum_{d=1}^{D}
        |y_d-\hat{x}_{0,A,d}|,
        \varepsilon
    \right).
    \label{eq:supp_dmd_normalization}
\end{equation}

The normalized pseudo-gradient is
\begin{equation}
    g_{\mathrm{DMD}}
    =
    \operatorname{nan\_to\_num}\left(
        \frac{
            \hat{x}_{0,F}-\hat{x}_{0,A}
        }{\nu(y)}
    \right),
    \label{eq:supp_dmd_gradient}
\end{equation}
where $\operatorname{nan\_to\_num}$ denotes
numerical sanitization of non-finite values.

The student surrogate is defined as
\begin{equation}
    \mathcal{L}_{\mathrm{DMD}}
    =
    \frac{1}{2D}
    \left\|
        y-\operatorname{sg}
        (y-g_{\mathrm{DMD}})
    \right\|_2^2.
    \label{eq:supp_dmd_surrogate}
\end{equation}

The stop-gradient operator fixes the regression target
during the student update.
Consequently, for a single sample,
\begin{equation}
    \nabla_y\mathcal{L}_{\mathrm{DMD}}
    =
    \frac{1}{D}g_{\mathrm{DMD}}.
    \label{eq:supp_dmd_endpoint_gradient}
\end{equation}
The corresponding student parameter gradient is
\begin{equation}
    \nabla_{\theta}\mathcal{L}_{\mathrm{DMD}}
    =
    \frac{1}{D}
    J_{\theta}(y)^{\top}g_{\mathrm{DMD}}.
    \label{eq:supp_dmd_parameter_gradient}
\end{equation}

This surrogate directly injects the anchored
distribution-matching signal into the student
sampling path.
The anchor and fake estimator predictions remain
detached throughout this update, separating
distribution estimation from student optimization.

\paragraph{Gradient-carrying sampling transition.}
The distribution-matching objective is evaluated
at the endpoint of the complete student rollout.
Gradient propagation can be restricted to a
selected sampling transition and the downstream
computational path connecting that transition
to the generated endpoint.

Let $\ell$ denote the selected transition.
The preceding student states can be generated
without gradient tracking, while the differentiable
path from transition $\ell$ to the final sample
provides the endpoint correction.

This formulation preserves the forward sampling
procedure while controlling the training computation
graph.
Furthermore, the noise-level distribution used
for estimator training and DMD queries is defined
independently of the student's discrete Euler grid,
allowing endpoint matching over a continuous
range of perturbation levels.

\subsection{Gradient Coordination}
\label{sec:supp_gradient_coordination}

The trajectory and anchored distribution objectives
provide complementary supervision over the same
student parameters. Prior work on multi-objective optimization
addresses gradient magnitude balancing and directional
conflict~\cite{chen2018gradnorm,yu2020pcgrad}.
StepBridge coordinates these objectives through
asymmetric gradient projection and adaptive
gradient scaling, controlling both the direction
and magnitude of the auxiliary distribution signal.

Let $\theta_s$ denote the shared trainable student
parameters.
The two objective gradients are
\begin{equation}
    g_O=\nabla_{\theta_s}
        \mathcal{L}_{\mathrm{OPD}},
    \qquad
    g_D=\nabla_{\theta_s}
        \mathcal{L}_{\mathrm{DMD}}.
\end{equation}
Gradient statistics are computed over this shared
parameter space, excluding the Pivot and auxiliary
flow-estimator parameters.

\paragraph{Asymmetric gradient projection.}
The alignment of the two objectives can be measured
using their gradient cosine similarity:
\begin{equation}
    \cos(g_O,g_D)
    =
    \frac{g_O^{\top}g_D}
    {\|g_O\|_2\|g_D\|_2+\varepsilon}.
\end{equation}
A negative inner product indicates that the
distribution-matching gradient contains a component
opposing the trajectory gradient.

For $\|g_O\|_2>0$, the auxiliary gradient can be
decomposed into parallel and orthogonal components:
\begin{equation}
    \begin{aligned}
        g_D^{\parallel}
        &=
        \frac{g_O^{\top}g_D}
             {\|g_O\|_2^2}g_O,\\
        g_D^{\perp}
        &=g_D-g_D^{\parallel}.
    \end{aligned}
\end{equation}

Following the asymmetric formulation in
Eq.~\eqref{eq:gradient_projection}, StepBridge
attenuates the opposing component of the
auxiliary gradient:
\begin{equation}
    \tilde{g}_D
    =
    g_D
    -
    \beta_s
    \frac{\min(0,g_O^{\top}g_D)}
         {\|g_O\|_2^2+\varepsilon}
    g_O,
    \label{eq:supp_asymmetric_projection}
\end{equation}
where $\beta_s\in[0,1]$ determines the projection
strength.

When $g_O^{\top}g_D\geq0$, the auxiliary gradient
is retained unchanged.
For conflicting gradients, the projected inner
product satisfies
\begin{equation}
    \begin{aligned}
        g_O^{\top}\tilde{g}_D
        =
        (g_O^{\top}g_D)
        \left(
        1-\beta_s
        \frac{\|g_O\|_2^2}
             {\|g_O\|_2^2+\varepsilon}
        \right).
    \end{aligned}
    \label{eq:supp_projected_inner_product}
\end{equation}

With full projection ($\beta_s=1$) and negligible
numerical regularization, the opposing component
is removed and the projected auxiliary gradient
is orthogonal to the OPD gradient.

This asymmetric design preserves the principal
trajectory direction while retaining the aligned
and orthogonal components of the distribution
signal.
In contrast to symmetric gradient modification,
only the auxiliary gradient is adjusted,
maintaining the distinct supervisory roles
of the two objectives.

\paragraph{Adaptive gradient scaling.}
After projection, the effective contribution of
the auxiliary objective is determined by both its
remaining gradient magnitude and its optimization
weight.

We distinguish the raw and projected gradient ratios:
\begin{equation}
    \begin{aligned}
        \rho_t^{\mathrm{raw}}
        &=
        \frac{\lambda_t\|g_D\|_2}
             {\|g_O\|_2+\varepsilon},\\
        \rho_t
        &=
        \frac{\lambda_t\|\tilde{g}_D\|_2}
             {\|g_O\|_2+\varepsilon}.
    \end{aligned}
    \label{eq:supp_effective_gradient}
\end{equation}

The adaptive controller monitors the projected
ratio $\rho_t$, corresponding to the auxiliary
gradient available after directional coordination.
This directly couples magnitude control with
the asymmetric projection mechanism.

To obtain a stable estimate across optimization
steps, we maintain an exponential moving average:
\begin{equation}
    \bar{\rho}_t
    =
    \beta_{\mathrm{ema}}\bar{\rho}_{t-1}
    +(1-\beta_{\mathrm{ema}})\rho_t,
    \label{eq:supp_gradient_ema}
\end{equation}
where $\beta_{\mathrm{ema}}\in[0,1)$ determines
the smoothing strength.

Given a target contribution ratio $\rho^*$,
the auxiliary weight is adjusted through a
multiplicative feedback controller:
\begin{equation}
    \begin{aligned}
        m_t
        &=
        \operatorname{clip}\left(
            \frac{\rho^*}
                 {\bar{\rho}_t+\varepsilon},
            1-2\eta,\,
            1+\eta
        \right),\\
        \lambda_{t+1}
        &=
        \operatorname{clip}\left(
            \lambda_t m_t,\,
            0,\,
            \lambda_{\max}
        \right),
    \end{aligned}
    \label{eq:supp_adaptive_controller}
\end{equation}
where $\eta$ controls the adjustment rate and
$\lambda_{\max}$ bounds the auxiliary weight.
The controller starts from a positive initial
weight, with $0<\eta<1/2$ ensuring positive
multiplicative adjustment factors.

When the projected auxiliary contribution is
below the target ratio, the controller increases
its weight.
Conversely, when the contribution exceeds the
target, the weight is reduced.
This adaptive mechanism accommodates variations
in gradient magnitude across training stages and
different base students.

\paragraph{Progressive introduction of the auxiliary signal.}
An optional introduction ramp $\gamma_t\in[0,1]$
controls the effective distribution-matching weight:
\begin{equation}
    \lambda_t^{\mathrm{eff}}
    =
    \lambda_t\gamma_t.
\end{equation}
When the ramp is disabled, $\gamma_t=1$.

The actual auxiliary-to-OPD contribution ratio
used in the student update is therefore
\begin{equation}
    \rho_t^{\mathrm{eff}}
    =
    \frac{
        \lambda_t^{\mathrm{eff}}
        \|\tilde{g}_D\|_2
    }{
        \|g_O\|_2+\varepsilon
    }
    =
    \gamma_t\rho_t.
    \label{eq:supp_ramped_ratio}
\end{equation}

This separates the gradient-balancing policy
from the progressive introduction of the
distribution objective.
The controller establishes the relative magnitude
of the projected auxiliary gradient, while the
ramp determines its effective contribution
during the introduction stage.

\paragraph{Calibration-based magnitude control.}
The implementation additionally supports a
calibration-based alternative that estimates
a fixed auxiliary weight from initial gradient
norm measurements.

For the $q$-th valid calibration probe, the
candidate weight is
\begin{equation}
    \lambda^{(q)}
    =
    \min\left(
        \lambda_{\max},
        \rho^*
        \frac{\|g_O^{(q)}\|_2}
             {\|g_D^{(q)}\|_2+\varepsilon}
    \right).
    \label{eq:supp_calibration_probe}
\end{equation}
Given a collection $\mathcal{Q}$ of valid probes,
the calibrated weight is
\begin{equation}
    \lambda_{\mathrm{cal}}
    =
    \frac{1}{|\mathcal{Q}|}
    \sum_{q\in\mathcal{Q}}\lambda^{(q)}.
    \label{eq:supp_calibration_weight}
\end{equation}

This alternative calibrates the auxiliary weight
using the raw gradient norms and subsequently
holds it fixed.
The anchored objective and asymmetric projection
remain unchanged.
The adaptive controller instead continuously
balances the projected gradient contribution
throughout optimization.

\paragraph{Coordinated student update.}
Combining directional projection and magnitude
control gives the final shared-parameter gradient:
\begin{equation}
    g_{\mathrm{total}}
    =
    g_O+\lambda_t^{\mathrm{eff}}\tilde{g}_D.
    \label{eq:supp_total_gradient}
\end{equation}

Equivalently, the projected update can be expressed
as a correction to the unprojected joint gradient:
\begin{equation}
    g_{\mathrm{total}}
    =
    g_O+\lambda_t^{\mathrm{eff}}g_D+\Delta g,
\end{equation}
where
\begin{equation}
    \Delta g
    =
    -\lambda_t^{\mathrm{eff}}\beta_s
    \frac{\min(0,g_O^{\top}g_D)}
         {\|g_O\|_2^2+\varepsilon}
    g_O.
    \label{eq:supp_gradient_correction}
\end{equation}

This formulation enables the projected gradient
to be implemented directly in the shared student
parameter space.
The Pivot retains its trajectory-supervision
gradient, and the auxiliary flow estimators
retain their respective flow regression gradients.

Through this coordinated update, StepBridge
integrates local trajectory guidance and global
endpoint distribution alignment into a single
student optimization process.

\subsection{Training and Inference}
\label{sec:supp_training_procedure}

\paragraph{Overall training procedure.}
StepBridge organizes the training process into
three complementary optimization branches:
segment-wise trajectory supervision, auxiliary
flow estimation, and anchored student
distribution matching.

The principal training procedure consists of
the following operations:
\begin{enumerate}
    \setlength{\itemsep}{2pt}
    \setlength{\parsep}{0pt}

    \item \textbf{Reference-based initialization.}
    Initialize the student from the corresponding
    higher-step distilled checkpoint and retain
    a frozen copy as the endpoint reference.
    The separate multi-step teacher supplies
    trajectory-level velocity guidance.

    \item \textbf{Segment-wise trajectory supervision.}
    At the active student segment, predict the
    base velocity and Pivot coefficients.
    Construct the boundary-preserving proxy
    trajectory, sample valid query windows,
    and obtain teacher-guided midpoint targets.
    Optimize the interval-averaged OPD objective.

    \item \textbf{Auxiliary distribution estimation.}
    Generate independent reference and detached
    student endpoints using their respective
    native sampling schedules.
    Update the anchor and fake flow estimators
    using rectified-flow regression.

    \item \textbf{Anchored distribution matching.}
    Generate a separate student endpoint and
    query both flow estimators at its perturbed
    state.
    Construct the normalized DMD pseudo-gradient
    and propagate the endpoint correction through
    the selected student sampling path.

    \item \textbf{Coordinated student optimization.}
    Measure the trajectory and distribution
    gradients over the shared student parameters.
    Apply asymmetric projection and adaptive
    gradient scaling to construct the coordinated
    student update.

    \item \textbf{On-policy segment progression.}
    Advance the OPD trajectory using the detached
    student Euler endpoint and continue supervision
    on the subsequent sampling segment.
\end{enumerate}

The three optimization branches operate on
the states appropriate to their respective
objectives.
The OPD branch uses student-induced intermediate
trajectory states, the auxiliary estimators
use independently generated endpoints, and
the DMD branch uses a differentiable student
endpoint.

This separation allows StepBridge to integrate
complementary supervision signals while maintaining
a unified student generator.

\paragraph{Student parameterization.}
\label{sec:supp_parameterization}

StepBridge operates over the trainable parameter
set $\theta_s\in\Theta_{\mathcal{P}}$ determined
by the underlying student parameterization
policy $\mathcal{P}$.

The trajectory objective, anchored distribution
objective, gradient measurements, and asymmetric
projection are all defined in this shared
parameter space.
The formulation therefore accommodates both
parameter-efficient adaptation (e.g., LoRA~\cite{supp_hu2022lora})
and full-model fine-tuning while preserving the native training
parameterization of each base student.

The Pivot decoder and the two auxiliary flow
estimators maintain separate trainable parameters:
\begin{equation}
    \omega,\qquad \phi_A,\qquad \phi_F.
\end{equation}
The reference generator $G_A$ and the multi-step
teacher $T_{\psi}$ remain frozen throughout
student optimization.

\paragraph{Separation of training objectives.}
The overall optimization structure can be
summarized as
\begin{equation}
    \begin{aligned}
        \theta_s
        &:\quad
        g_O+\lambda_t^{\mathrm{eff}}\tilde{g}_D,\\
        \omega
        &:\quad
        \nabla_{\omega}\mathcal{L}_{\mathrm{OPD}},\\
        \phi_A
        &:\quad
        \nabla_{\phi_A}\mathcal{L}_A,\\
        \phi_F
        &:\quad
        \nabla_{\phi_F}\mathcal{L}_F.
    \end{aligned}
    \label{eq:supp_parameter_updates}
\end{equation}

The student integrates the coordinated trajectory
and endpoint objectives, while the Pivot and
auxiliary estimators are optimized through their
respective supervision signals.
This parameter-level separation provides a clear
implementation of the complementary learning
objectives in StepBridge.

\paragraph{Inference without additional overhead.}
All auxiliary components are used exclusively
during training.
After optimization, the Pivot decoder, frozen
reference generator, multi-step teacher, and
auxiliary flow estimators are discarded.

The optimized student follows its original
sampling schedule:
\begin{equation}
    x_{i+1}
    =
    x_i+\Delta\sigma_i
    v_{\theta^*}(x_i,\sigma_i,c),
    \qquad i=0,\ldots,N-1.
\end{equation}
The final generated sample is
\begin{equation}
    \hat{x}
    =
    G_{\theta^*}(z,c;\mathcal{S}_S),
    \qquad
    \operatorname{NFE}=N.
    \label{eq:supp_inference}
\end{equation}

In the two-step setting studied in this work,
the optimized generator retains exactly two
denoising evaluations.
The boundary-preserving Pivot representation
ensures that the richer training trajectory
remains compatible with the original Euler
transitions, while anchored distribution matching
transfers the endpoint characteristics of the
higher-step reference into the student parameters.

Consequently, StepBridge enhances the student
through complementary training-time supervision
without modifying its deployed architecture,
sampling schedule, or inference evaluation budget.

\section{Experimental Setup and Reproducibility}
\label{sec:supp_protocol}
\label{sec:experimental_supplement}

\subsection{Experimental Protocol}
\label{sec:supp_exp_protocol}

\paragraph{Generation and evaluation settings.}
Table~\ref{tab:dataset_protocol} summarizes the generation
and evaluation settings of the main 1.3B experiments
(Sec.~\ref{sec:exp_setup}), using the Wan2.1
backbone~\cite{wan2025} and held-out VBench
prompts~\cite{supp_huang2024vbench}.
All videos in the main evaluation are generated at a
resolution of $480\times832$ with 81 frames.
For each paired comparison, StepBridge retains the native
student parameterization and the original two-step Euler
inference schedule, ensuring a consistent inference budget
between the base student and its StepBridge-enhanced counterpart.

The corresponding frozen four-step generator serves as both
the student initialization and the endpoint distribution
reference, while the pretrained multi-step teacher provides
trajectory-level OPD supervision.
These two generators provide complementary supervision during
training and are discarded after optimization.

\begin{table}[t]
    \centering
    \caption{
    \textbf{Experimental configuration of the main 1.3B evaluation.}
    All paired comparisons between the original two-step
    students and their StepBridge-enhanced counterparts
    follow the same generation and evaluation protocol.
    }
    \label{tab:dataset_protocol}
    \footnotesize
    \setlength{\tabcolsep}{3pt}
    \renewcommand{\arraystretch}{1.05}
    \begin{tabular}{
        @{}p{0.47\columnwidth}p{0.46\columnwidth}@{}
    }
        \toprule
        \textbf{Setting} & \textbf{Configuration} \\
        \midrule
        Multi-step teacher & Wan2.1 (1.3B) \\
        Training prompts & Matched prompt pool \\
        Evaluation prompts & Held-out VBench prompts \\
        Video resolution & $480\times832$ \\
        Frames per video & 81 \\
        Student inference & 2 Euler steps \\
        Frozen reference & 4-step generator \\
        Random seeds & 5 \\
        Experimental hardware & 8 H200 GPUs \\
        Student parameterization & Native to base method \\
        \bottomrule
    \end{tabular}
\end{table}

\paragraph{Sampling steps and network evaluations.}
We distinguish sampling steps from actual network evaluations
when characterizing the inference budget.
For the original Wan2.1 teacher, the value of 50 reported
in Table~\ref{tab:main_quality} denotes the number of
sampling steps, corresponding to 100 actual DiT evaluations
as reported in Table~\ref{tab:inference_efficiency}.

For the distilled students evaluated in this work, each
sampling step requires a single DiT evaluation.
The two-step and four-step generation settings therefore
correspond to two and four network evaluations, respectively.
Throughout the distilled-model comparisons, NFE denotes
the actual number of network evaluations.
StepBridge preserves this inference budget by introducing
additional supervision exclusively during training.

\paragraph{Baseline compatibility.}
The main 1.3B evaluation covers
SMD~\cite{zhang2026smd},
DMD~\cite{yin2024dmd},
DMD2~\cite{yin2024dmd2},
rCM~\cite{zheng2026rcm},
and AnyFlow~\cite{anyflow2026}.
The supplementary evaluation further extends the comparison
to ADV~\cite{you2026adaptive} and investigates the
generalization of StepBridge to the Wan2.1-14B backbone.

For each base distillation method, StepBridge preserves
its native student parameterization and sampling procedure.
In the main setting, SMD adopts LoRA-based adaptation,
DMD employs full-model fine-tuning, and DMD2 retains its
official parameterization.
This design enables StepBridge to complement different
distillation frameworks without imposing a unified
parameterization on their student models.

\paragraph{Evaluation across model scales.}
The configuration in Table~\ref{tab:dataset_protocol}
specifically describes the principal 1.3B evaluation
presented in the main paper.
The supplementary 14B experiments extend the same
StepBridge framework to a substantially larger backbone,
while retaining the corresponding native student and
reference configurations.
Both backbone scales share a unified optimization recipe,
including learning rates, batch size, student optimization
steps, and auxiliary estimator update frequencies.
The detailed training configurations and computational
costs are provided in Table~\ref{tab:supp_training_config}.

This evaluation protocol enables systematic comparisons
across different distillation paradigms and backbone
scales while maintaining a consistent two-step inference
budget for each matched student comparison.

\subsection{Evaluation Metrics}
VBench~\cite{supp_huang2024vbench} Total, Quality, and Semantic scores are reported on the aggregate
score scale used in Table~\ref{tab:main_quality}. The dimension-level scores
Su.Co., Ba.Co., Te.Fl., Mo.Sm., Dy.De., and Ae.Qu. denote subject consistency,
background consistency, temporal flickering, motion smoothness, dynamic
degree, and aesthetic quality, respectively. Higher values are preferred
for these VBench dimensions. In particular, Te.Fl. measures temporal
stability in the VBench convention, whereas the Flicker column in
Table~\ref{tab:cross_seed_diversity} is expressed as a lower-is-better
quantity. Cross-seed LPIPS~\cite{supp_zhang2018lpips} provides a complementary measure of perceptual
variation between generations for the same prompt; it is interpreted jointly
with visual quality and consistency rather than as a standalone measure of
generation quality.

Where available, aggregate scores are accompanied by standard deviations
over random seeds. A score without a reported deviation is retained as
reported and is not interpreted as having zero variance. The supplementary
visualizations distinguish variation across seeds from variation across
frames of a generated video.

\subsection{Training Configuration and Computational Cost}
\label{sec:supp_training_config}

\paragraph{Training configuration.}
Table~\ref{tab:supp_training_config} summarizes the training
configuration and computational cost of StepBridge on the
Wan2.1-1.3B and Wan2.1-14B backbones.
Both models are trained on eight NVIDIA H200 GPUs for
$1{,}000$ student optimization steps with a batch size of $8$.
We adopt a unified set of optimization hyperparameters across
the two model scales, including the learning rates of the
student, Pivot decoder, and auxiliary flow estimators.

Specifically, the student and Pivot decoder are optimized
with a learning rate of $2\times10^{-6}$, while both the
fake and anchor estimators use a lower learning rate of
$4\times10^{-7}$.
This configuration balances student optimization and
auxiliary distribution estimation.
We adopt the same learning rates and update frequencies
across both backbones, providing a unified training recipe
for StepBridge across different model scales.

\paragraph{Auxiliary estimator update frequency.}
For each student optimization step, we perform five updates
of the fake estimator and three updates of the anchor estimator.
The more frequent updates of the fake estimator enable it
to closely track the evolving student endpoint distribution,
while the anchor estimator learns the stationary endpoint
distribution of the frozen reference generator.
This asymmetric update strategy reflects the distinct roles
of the two estimators in anchored distribution matching.

\begin{table}[t]
    \centering
    \caption{
    \textbf{Training configuration and computational cost
    of StepBridge.}
    Both backbones share the same optimization hyperparameters
    and auxiliary estimator update frequencies.
    Training time denotes the wall-clock time for
    $1{,}000$ student optimization steps on eight H200 GPUs.
    }
    \label{tab:supp_training_config}
    \vspace{-2mm}
    \footnotesize
    \setlength{\tabcolsep}{4pt}
    \renewcommand{\arraystretch}{1.12}
    \begin{tabular*}{\columnwidth}{
        @{\extracolsep{\fill}}lcc@{}
    }
        \toprule
        \textbf{Configuration}
        & \textbf{Wan2.1-1.3B}
        & \textbf{Wan2.1-14B} \\
        \midrule

        \multicolumn{3}{l}{
            \textit{Training resources}
        } \\
        GPU type
        & H200 & H200 \\
        Number of GPUs
        & 8 & 8 \\
        Student optimization steps
        & 1,000 & 1,000 \\
        Batch size
        & 8 & 8 \\

        \midrule
        \multicolumn{3}{l}{
            \textit{Learning rates}
        } \\
        Student
        & $2\times10^{-6}$ & $2\times10^{-6}$ \\
        Pivot decoder
        & $2\times10^{-6}$ & $2\times10^{-6}$ \\
        Fake estimator
        & $4\times10^{-7}$ & $4\times10^{-7}$ \\
        Anchor estimator
        & $4\times10^{-7}$ & $4\times10^{-7}$ \\

        \midrule
        \multicolumn{3}{l}{
            \textit{Updates per student step}
        } \\
        Student
        & 1 & 1 \\
        Fake estimator
        & 5 & 5 \\
        Anchor estimator
        & 3 & 3 \\

        \midrule
        \multicolumn{3}{l}{
            \textit{Computational cost}
        } \\
        Training time (h)
        & $\approx 20.3$ & $\approx 68.2$ \\
        Average time per step (s)
        & $\approx 73.1$ & $\approx 245.5$ \\
        \bottomrule
        
    \end{tabular*}
    \vspace{-3mm}
\end{table}

\paragraph{Training cost and scalability.}
Under the same hardware configuration and optimization budget,
StepBridge completes training in $20.3$ hours on the 1.3B
backbone and $68.2$ hours on the 14B backbone, corresponding
to $162.4$ and $545.6$ GPU hours, respectively.
The 14B backbone requires approximately $3.36\times$ the
training time of its 1.3B counterpart under the reported
configuration.

These results demonstrate the applicability of StepBridge
across substantially different backbone scales using a
consistent optimization recipe.
Combined with the quantitative results reported in
Sec.~\ref{sec:supp_evaluation}, the training configuration
highlights the effectiveness of StepBridge in enhancing
pretrained few-step students within a fixed budget of
$1{,}000$ student optimization steps.

Importantly, the computational cost associated with the
Pivot decoder, teacher supervision, and auxiliary flow
estimators is confined to training.
After optimization, only the enhanced student is retained
for inference, preserving the original two-step sampling
schedule and inference evaluation budget.

\paragraph{Training and deployment budgets.}
The computational costs reported in
Table~\ref{tab:supp_training_config}
include student optimization, Pivot-based trajectory
supervision, teacher queries, reference sampling, and
auxiliary estimator updates.

These operations are confined to the training stage.
The deployed generator retains the original student
architecture and two-step sampling schedule.
Accordingly, the training cost and inference evaluation
budget are reported separately, providing a complete
characterization of the computational requirements
of StepBridge across different backbone scales.

\section{Additional Ablations and Analysis}
\label{sec:supp_ablations}

\subsection{Component Ablations on DMD and DMD2}
\label{sec:supp_component_ablations}
To complement the SMD ablation in Table~\ref{tab:ablation_objectives},
Tables~\ref{tab:ablation_dmd_stepbridge} and
\ref{tab:ablation_dmd2_stepbridge} report the same sequence of objective
and coordination variants for DMD and DMD2~\cite{yin2024dmd,yin2024dmd2}.
The OPD-only and Anchor-DMD
rows isolate trajectory supervision and anchored endpoint matching,
respectively, building on on-policy velocity supervision~\cite{zhang2026smd}
and distribution matching~\cite{yin2024dmd}. Joint objectives combines the two without the proposed
coordination, while the subsequent rows progressively introduce adaptive
gradient scaling, asymmetric projection, and interval-averaged velocity
supervision. All comparisons use the two-step student setting.
\begin{table}[t]
\centering
\caption{Component ablation of DMD + StepBridge. O.: OPD; D.: anchored DMD; As.G.: adaptive gradient scaling; As.P.: asymmetric projection; Int.V.: interval-averaged velocity supervision. The full model corresponds to Table~\ref{tab:main_quality}.}
\vspace{-2mm}
\label{tab:ablation_dmd_stepbridge}
\footnotesize
\renewcommand{\arraystretch}{1.05}
\setlength{\tabcolsep}{1.5pt}
\begin{tabular*}{\columnwidth}{@{\extracolsep{\fill}}lcccccccc@{}}
\toprule
\textbf{Variant}
& \textbf{O.}
& \textbf{D.}
& \textbf{As.G.}
& \textbf{As.P.}
& \textbf{Int.V.}
& \textbf{Total} $\uparrow$
& \textbf{Qual.} $\uparrow$
& \textbf{Sem.} $\uparrow$ \\
\midrule
OPD only
& \gc & - & - & - & -
& 77.58 & 79.58 & 69.56  \\

Anchor-DMD
& - & \gc & - & - & -
& 82.36 & 83.24 & 78.86 \\

Joint objectives
& \gc & \gc & - & - & -
& 82.05 & 83.17 & 77.58 \\

+ Adaptive scaling
& \gc & \gc & \gc & - & -
& 82.56 & 83.60 & 78.38 \\

Point-velocity sup.
& \gc & \gc & \gc & \gc & -
& 83.41 & 84.45 & 79.24 \\

\textbf{Full StepBridge}
& \gc & \gc & \gc & \gc & \gc
& \textbf{83.78} & \textbf{84.75} & \textbf{79.91} \\
\bottomrule
\end{tabular*}
\vspace{-4mm}
\end{table}

\begin{table}[t]
\centering
\caption{Component ablation of DMD2 + StepBridge. O.: OPD; D.: anchored DMD; As.G.: adaptive gradient scaling; As.P.: asymmetric projection; Int.V.: interval-averaged velocity supervision. The full model corresponds to Table~\ref{tab:main_quality}.}
\vspace{-2mm}
\label{tab:ablation_dmd2_stepbridge}
\footnotesize
\renewcommand{\arraystretch}{1.05}
\setlength{\tabcolsep}{1.5pt}
\begin{tabular*}{\columnwidth}{@{\extracolsep{\fill}}lcccccccc@{}}
\toprule
\textbf{Variant}
& \textbf{O.}
& \textbf{D.}
& \textbf{As.G.}
& \textbf{As.P.}
& \textbf{Int.V.}
& \textbf{Total} $\uparrow$
& \textbf{Qual.} $\uparrow$
& \textbf{Sem.} $\uparrow$ \\
\midrule
OPD only
& \gc & - & - & - & -
& 80.11 & 81.79 &  73.40 \\

Anchor-DMD
& - & \gc & - & - & -
& 81.50 & 82.76 & 76.46 \\

Joint objectives
& \gc & \gc & - & - & -
& 81.23 & 82.41 & 76.54 \\

+ Adaptive scaling
& \gc & \gc & \gc & - & -
& 81.70 & 82.84 & 77.16 \\

Point-velocity sup.
& \gc & \gc & \gc & \gc & -
& 83.08 & 84.23 & 78.50 \\

\textbf{Full StepBridge}
& \gc & \gc & \gc & \gc & \gc
& \textbf{83.31} & \textbf{84.27} & \textbf{79.44} \\
\bottomrule
\end{tabular*}
\vspace{-4mm}
\end{table}

\paragraph{Complementary objectives and gradient conflict.}
For DMD, Anchor-DMD alone scores $82.36$ in Total, compared with $77.58$
for OPD alone. Simply combining the objectives lowers Total to $82.05$,
a decrease of $0.31$ relative to Anchor-DMD. DMD2 exhibits a similar
pattern: the Anchor-DMD and uncoordinated joint variants obtain $81.50$
and $81.23$, respectively. Together with the corresponding SMD result,
these comparisons indicate that adding trajectory supervision to endpoint
matching is not sufficient by itself to improve the aggregate score.

\paragraph{Effect of gradient coordination.}
Adaptive scaling increases Total from $82.05$ to $82.56$ for DMD and
from $81.23$ to $81.70$ for DMD2. Adding asymmetric projection in the
point-velocity variant further increases these scores to $83.41$ and
$83.08$, respectively. The improvements are consistent with the motivation
for coordinating the relative magnitude and direction of the auxiliary
gradient rather than using an unmodified sum of objectives.

\paragraph{Effect of interval supervision.}
Replacing point-velocity targets with interval-averaged supervision increases
Total by $0.37$ for DMD and $0.23$ for DMD2. Semantic scores also increase,
from $79.24$ to $79.91$ and from $78.50$ to $79.44$, respectively.
The full variants achieve the highest Total, Quality, and Semantic scores
in their respective ablation tables. Unlike the SMD ablation, where the
point-velocity variant has the highest Semantic score, the interval-based
variant improves all three aggregate scores for both DMD and DMD2.
Thus the contribution of the interval objective is complementary to
gradient coordination, although its effect on individual metrics depends
on the base student.

\subsection{Interpretation of Gradient Coordination}
\label{sec:supp_mechanism}
The ablations can be interpreted together with the gradient geometry
in Fig.~\ref{fig:gradient_analysis}. At the illustrated training probe,
the OPD and DMD gradients form an obtuse angle of $107.3^\circ$, so
the auxiliary gradient has a component that opposes the OPD direction.
Building on conflict-aware gradient projection~\cite{yu2020pcgrad},
the asymmetric projection in Eq.~\eqref{eq:gradient_projection} attenuates
this component while preserving the primary trajectory gradient. For full
projection, ignoring numerical regularization, the projected DMD gradient
has zero inner product with the OPD gradient in a conflicting update.
The effective-ratio controller then regulates its relative magnitude
(Sec.~\ref{sec:supp_gradient_coordination}), adapting the principle of
gradient magnitude balancing~\cite{chen2018gradnorm} to the asymmetric update.

The illustrated probe and component ablations provide complementary
evidence: the former demonstrates the geometry of a conflicting update,
whereas the latter measures the effect of adding the coordination
mechanisms on generation scores. They do not establish the frequency of
conflict over the entire training process.

\section{Extended Evaluation and Robustness}
\label{sec:supp_evaluation}

\subsection{Extension to ADV and rCM}
\label{sec:supp_generalization}

\paragraph{Large-backbone experimental protocol.}
The experimental configuration described in the main paper
corresponds to the principal evaluation on the Wan2.1-1.3B
backbone.
To further examine the scalability of StepBridge, we extend
the framework to the Wan2.1-14B backbone using the
corresponding model-scale-specific teacher and reference
generators.

Specifically, the pretrained Wan2.1-14B model provides
trajectory-level OPD supervision, while the corresponding
four-step distilled 14B checkpoint serves as both the
student initialization and the frozen endpoint reference.
The optimized 14B student retains the original two-step
inference schedule.

As summarized in Table~\ref{tab:supp_training_config},
we adopt the same learning rates, auxiliary estimator
update frequencies, batch size, and number of student
optimization steps across the 1.3B and 14B backbones.
This unified configuration facilitates the extension
of StepBridge to substantially larger generation models.

Table~\ref{tab:supp_adv_rcm} extends the main 1.3B evaluation to
ADV~\cite{you2026adaptive} and rCM~\cite{zheng2026rcm}. Compressing the original models from four to two evaluations reduces
Total from $81.74$ to $80.44$ for ADV and from $84.40$ to $83.51$ for rCM.
At the same two-step budget, StepBridge increases these scores to $81.22$
and $84.19$, recovering $60.0\%$ and approximately $76.4\%$ of the
corresponding Total-score losses.

The improvements take different forms across the two methods. ADV gains
$0.49$ in Quality and $1.98$ in Semantic, with higher background
consistency, motion smoothness, and aesthetic quality. Its subject
consistency and temporal-flickering score decrease slightly.
For rCM, Quality and Semantic increase by $0.68$ and $0.69$, respectively,
and Dynamic Degree increases from $0.7269$ to $0.8056$. The improved
rCM student approaches the four-step reference in both Total and Quality,
although subject consistency is lower. These results extend the evidence
for StepBridge beyond the three base methods studied in the main paper.
\begin{table*}[t]
\centering
\caption{VBench comparison of ADV and rCM on the 1.3B backbone at NFE$=4$ and NFE$=2$, and after StepBridge distillation to NFE$=2$. The \colorbox{suppbestbg}{\textbf{best}} and \colorbox{suppsecondbg}{\textbf{second-best}} values are highlighted among the four NFE$=2$ settings. The $\pm$ values denote the reported standard deviations over random seeds.}
\vspace{-2mm}
\label{tab:supp_adv_rcm}
\footnotesize
\setlength{\tabcolsep}{5pt}
\renewcommand{\arraystretch}{1.0}
\setlength{\aboverulesep}{0.4ex}
\setlength{\belowrulesep}{0.4ex}

\resizebox{\textwidth}{!}{%
\begin{tabular}{l c | c c c | c c c c c c}
\toprule
\textbf{Method}
& \textbf{NFE}
& \textbf{Total} $\uparrow$
& \textbf{Quality} $\uparrow$
& \textbf{Semantic} $\uparrow$
& \textbf{Su.Co.} $\uparrow$
& \textbf{Ba.Co.} $\uparrow$
& \textbf{Te.Fl.} $\uparrow$
& \textbf{Mo.Sm.} $\uparrow$
& \textbf{Dy.De.} $\uparrow$
& \textbf{Ae.Qu.} $\uparrow$ \\
\midrule

ADV & 4 & 81.74 \pmstd{.15} & 82.58 \pmstd{.25} & 78.36 \pmstd{.30} & 0.9588 & 0.9437 & 0.9681 & 0.9843 & 0.6111 & 0.6435 \\

rCM & 4 & 84.40 \pmstd{.22} & 85.20 \pmstd{.20} & 81.17 \pmstd{.30} & 0.9525 & 0.9598 & 0.9900 & 0.9804 & 0.8333 & 0.6476 \\
\midrule

ADV & 2 & 80.44 \pmstd{.16} & 81.37 \pmstd{.14} & 76.70 \pmstd{.48} & \suppbest{0.9635} & 0.9341 & 0.9744 & \suppsecond{0.9841} & 0.5000 & 0.6192 \\

rCM & 2 & \suppsecond{83.51 \pmstd{.27}} & \suppsecond{84.42 \pmstd{.24}} & \suppsecond{79.86 \pmstd{.65}} & 0.9527 & \suppsecond{0.9552} & \suppbest{0.9915} & 0.9808 & \suppsecond{0.7269} & \suppsecond{0.6470} \\
\midrule

ADV + \textcolor{bridgewarm}{StepBridge} & 2 & 81.22 \pmstd{.33} & 81.86 \pmstd{.35} & 78.68 \pmstd{.55} & \suppsecond{0.9605} & 0.9461 & 0.9685 & \suppbest{0.9848} & 0.5046 & 0.6409 \\

rCM + \textcolor{bridgewarm}{StepBridge} & 2 & \suppbest{84.19 \pmstd{.21}} & \suppbest{85.10 \pmstd{.19}} & \suppbest{80.55 \pmstd{.44}} & 0.9476 & \suppbest{0.9577} & \suppsecond{0.9906} & 0.9810 & \suppbest{0.8056} & \suppbest{0.6484} \\

\bottomrule
\end{tabular}%
}

\end{table*}

\subsection{Generalization to the 14B Backbone}
Table~\ref{tab:supp_rcm_smd_dmd_14b} reports the larger-backbone results
for SMD, DMD, and rCM~\cite{zhang2026smd,yin2024dmd,zheng2026rcm}.
The SMD baseline is particularly sensitive to step compression: its Total
decreases from $84.54$ at NFE$=4$ to $80.84$ at NFE$=2$.
StepBridge increases Total to $84.33$, recovering approximately $94.3\%$
of this gap. Quality improves from $82.37$ to $85.26$ and Semantic
from $74.73$ to $80.58$. The latter is slightly above the four-step
SMD score of $80.25$. Dynamic Degree and aesthetic quality also increase
substantially relative to the original two-step SMD student, whereas
background consistency, temporal-flickering score, and motion smoothness
decrease. Among the multi-seed two-step settings, SMD + StepBridge achieves
the highest Total and Quality.

For DMD, StepBridge improves Total from $83.97$ to $84.26$
($+0.29$) and Quality from $84.12$ to $84.77$ ($+0.65$),
recovering approximately $60.4\%$ of the Total-score gap to the
four-step DMD reference ($84.45$). Dynamic Degree also increases
from $0.4444$ to $0.5278$. The enhanced student achieves the
second-highest Total and Quality among the five two-step settings.
The original DMD student retains the highest Semantic score
($83.36$), while DMD + StepBridge ranks second ($82.23$).
All five two-step settings report multi-seed aggregate scores.
Together, the SMD and DMD results demonstrate that StepBridge
improves overall generation quality on the 14B backbone under
the same two-step inference budget.

\providecommand{\pmstd}[1]{{\scriptsize$\pm#1$}}

\begin{table*}[t]
\centering
\caption{VBench comparison on the 14B backbone. The \colorbox{suppbestbg}{\textbf{best}} and \colorbox{suppsecondbg}{\textbf{second-best}} values are highlighted among all five multi-seed NFE$=2$ settings. The $\pm$ values denote the reported standard deviations over random seeds.}
\vspace{-2mm}
\label{tab:supp_rcm_smd_dmd_14b}
\footnotesize
\setlength{\tabcolsep}{5pt}
\renewcommand{\arraystretch}{1.0}
\setlength{\aboverulesep}{0.4ex}
\setlength{\belowrulesep}{0.4ex}

\resizebox{\textwidth}{!}{%
\begin{tabular}{l c | c c c | c c c c c c}
\toprule
\textbf{Method}
& \textbf{NFE}
& \textbf{Total} $\uparrow$
& \textbf{Quality} $\uparrow$
& \textbf{Semantic} $\uparrow$
& \textbf{Su.Co.} $\uparrow$
& \textbf{Ba.Co.} $\uparrow$
& \textbf{Te.Fl.} $\uparrow$
& \textbf{Mo.Sm.} $\uparrow$
& \textbf{Dy.De.} $\uparrow$
& \textbf{Ae.Qu.} $\uparrow$ \\
\midrule

rCM & 4
& 84.52 \pmstd{.13} & 85.25 \pmstd{.14} & 81.62 \pmstd{.24}
& 0.9580 & 0.9678 & 0.9896 & 0.9800 & 0.7130 & 0.6692 \\

SMD & 4
& 84.54 \pmstd{.07} & 85.62 \pmstd{.06} & 80.25 \pmstd{.22}
& 0.9679 & 0.9586 & 0.9815 & 0.9861 & 0.8009 & 0.6619 \\

DMD & 4
& 84.45 \pmstd{.32} & 84.93 \pmstd{.40} & 82.55 \pmstd{.49}
& 0.9682 & 0.9709 & 0.9900 & 0.9866 & 0.5787 & 0.6617 \\
\midrule

rCM & 2
& 83.77 \pmstd{.11} & 84.37 \pmstd{.09} & 81.35 \pmstd{.21}
& 0.9584 & 0.9671 & \suppsecond{0.9896} & 0.9831 & 0.6620 & 0.6480 \\

SMD & 2
& 80.84 \pmstd{.07} & 82.37 \pmstd{.21} & 74.73 \pmstd{.56}
& 0.9580 & 0.9492 & 0.9864 & \suppbest{0.9887} & \suppsecond{0.7407} & 0.5931 \\

DMD & 2
& 83.97 \pmstd{.29} & 84.12 \pmstd{.40} & \suppbest{83.36 \pmstd{.31}}
& \suppbest{0.9732} & \suppbest{0.9722} & \suppbest{0.9913} & \suppsecond{0.9871} & 0.4444 & \suppbest{0.6602} \\
\midrule

SMD + \textcolor{bridgewarm}{StepBridge} & 2
& \suppbest{84.33 \pmstd{.13}} & \suppbest{85.26 \pmstd{.14}} & 80.58 \pmstd{.53}
& 0.9587 & 0.9487 & 0.9779 & 0.9841 & \suppbest{0.8417} & 0.6488 \\

DMD + \textcolor{bridgewarm}{StepBridge} & 2
& \suppsecond{84.26 \pmstd{.14}} & \suppsecond{84.77 \pmstd{.38}} & \suppsecond{82.23 \pmstd{.81}}
& \suppsecond{0.9710} & \suppsecond{0.9675} & 0.9894 & 0.9852 & 0.5278 & \suppsecond{0.6584} \\

\bottomrule
\end{tabular}%
}
\vspace{-4mm}
\end{table*}

\paragraph{Qualitative comparisons on the 14B backbone.}
Figures~\ref{fig:supp_smd_14b_qualitative} and~\ref{fig:supp_dmd_14b_qualitative}
complement the quantitative results in Table~\ref{tab:supp_rcm_smd_dmd_14b}
with frame-wise comparisons of SMD and DMD before and after StepBridge.
For each method, we visualize a steam train crossing a mountain viaduct
and a fire-breathing dragon flying above a city. Four frames are sampled
at $0.0$, $1.7$, $3.4$, and $5.0$ seconds, illustrating both the evolution
of the scene and the fine-grained appearance of its principal structures
under the same two-step inference budget.

\paragraph{SMD on 14B.}
Figure~\ref{fig:supp_smd_14b_qualitative} highlights improvements in
structural detail and scene appearance across the sampled frames.
In the railway sequence, SMD + StepBridge renders a richly textured
stone viaduct with distinguishable masonry, curved arches, and supporting
pillars. The exposed rock formations and vegetation on the mountainside
provide a more detailed natural environment than the relatively uniform
green slopes of the original SMD example. As the locomotive and camera
progress through the scene, the red passenger carriages, railway deck,
and evolving white smoke plume remain readily recognizable.
In the dragon sequence, StepBridge produces a more intricately rendered
creature, with pronounced head spikes, layered chest plates, articulated
claws, and richly textured wing membranes. These structures remain visible
as the dragon grows larger in the frame and the emitted flame evolves.
The contrast between the darker body surfaces, orange illumination, and
urban buildings further strengthens the visual separation of scene
components. These examples complement the increases in VBench Quality
from $82.37$ to $85.26$ and Dynamic Degree from $0.7407$ to $0.8417$,
illustrating the combination of detailed visual appearance and expressive
motion achieved by StepBridge on the larger SMD student.

\begin{figure*}[t]
    \centering
    \includegraphics[width=0.95\textwidth]{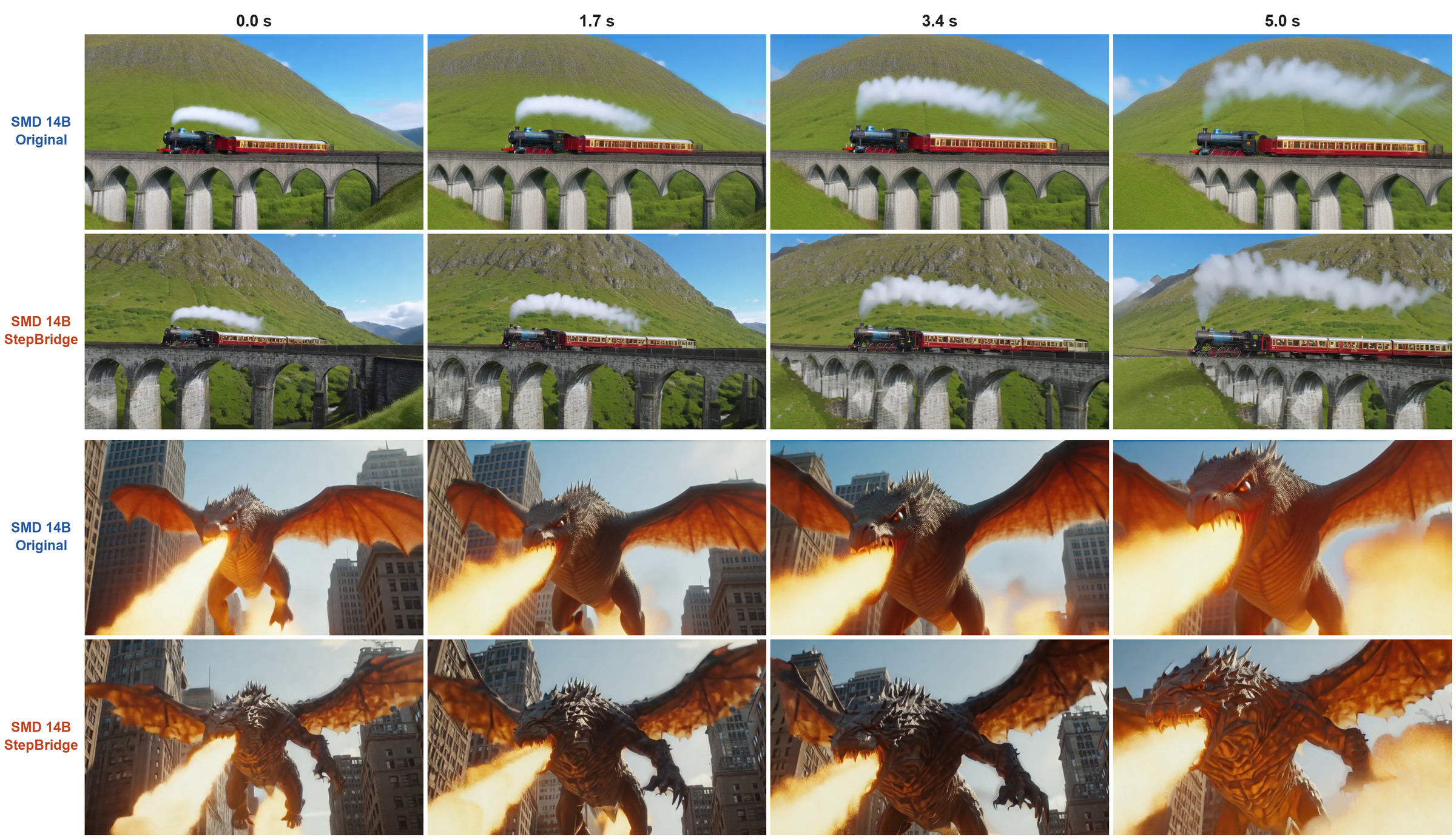}
    \caption{
    \textbf{Frame-wise qualitative comparison of SMD on the 14B backbone.}
    The first two rows show the railway example, and the last two rows
    show the fire-breathing dragon. Within each pair, the original
    two-step SMD is followed by SMD + StepBridge. Columns correspond
    to $0.0$, $1.7$, $3.4$, and $5.0$ seconds. StepBridge enriches
    masonry and terrain textures, dragon anatomy, and wing details
    while maintaining recognizable scene structures across frames.
    }
    \label{fig:supp_smd_14b_qualitative}
\end{figure*}

\paragraph{DMD on 14B.}
Figure~\ref{fig:supp_dmd_14b_qualitative} illustrates the complementary
benefits of StepBridge on the larger DMD student. In the railway scene,
the enhanced sequence depicts a train following a curved viaduct across
a rocky green landscape. The repeating arches, vertical pillars, carriage
windows, and curved railway deck form a coherent spatial composition as
the locomotive advances along the bridge. The changing smoke plume and
the evolving position of the train provide clear visual cues of motion,
while the textured mountainside and architectural structures remain
recognizable across the four frames.
In the dragon sequence, DMD + StepBridge combines a distinctive silhouette
with expressive changes in flame shape, wing configuration, and surface
illumination. The elongated jaw, sharp teeth, dorsal spikes, wing supports,
and claws remain clearly distinguishable against the city skyline.
Warm highlights on the wings and body reinforce the three-dimensional
appearance of the creature, while the surrounding skyscrapers provide
consistent spatial context. These qualitative examples complement the
improvement in VBench Quality from $84.12$ to $84.77$ and Dynamic Degree
from $0.4444$ to $0.5278$.
Together with the SMD comparison, the 14B results illustrate how
StepBridge enhances visual fidelity and supports meaningful temporal
variation across different distillation methods without increasing NFE.

\begin{figure*}[t]
    \centering
    \includegraphics[width=0.95\textwidth]{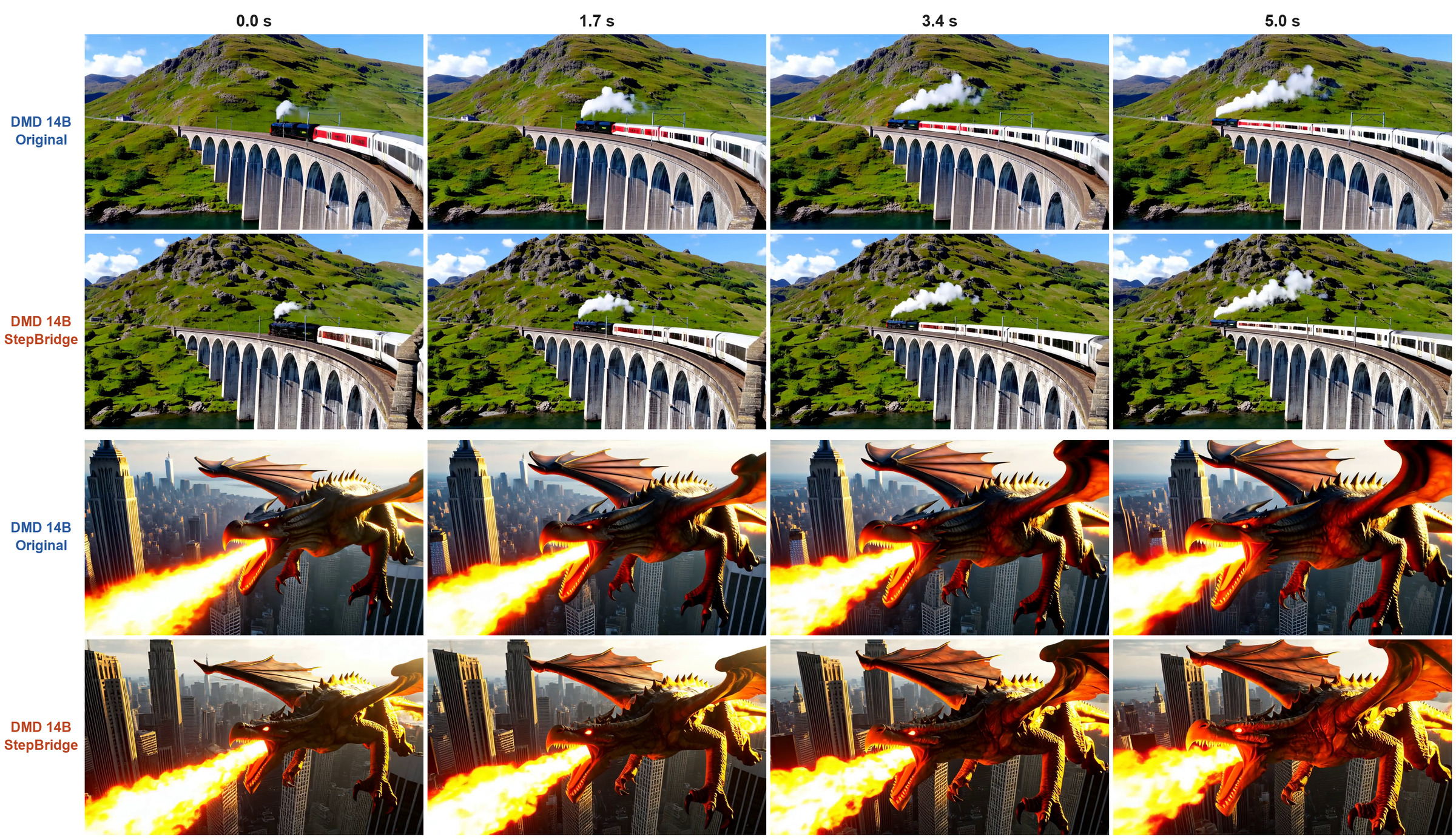}
    \caption{
    \textbf{Frame-wise qualitative comparison of DMD on the 14B backbone.}
    The first two rows show the railway example, and the last two rows
    show the fire-breathing dragon. Each pair compares the original
    two-step DMD with DMD + StepBridge at $0.0$, $1.7$, $3.4$, and
    $5.0$ seconds. The enhanced sequences highlight coherent railway
    geometry, detailed organic structures, and expressive smoke and
    flame effects across the sampled frames.
    }
    \label{fig:supp_dmd_14b_qualitative}
\end{figure*}

\subsection{Inference Efficiency and Statistical Interpretation}
\label{sec:supp_efficiency_robustness}
\label{sec:supp_statistical_reliability}
StepBridge adds reference sampling, auxiliary score estimation, and
trajectory supervision during training. These components are discarded
at inference, preserving the two-step sampling procedure of the underlying
distilled models~\cite{zhang2026smd,yin2024dmd,yin2024dmd2}.
As reported in Table~\ref{tab:inference_efficiency}, all three StepBridge
variants use two DiT evaluations and have a measured latency of $1.84$ s,
compared with $1.88$, $1.64$, and $1.85$ s for SMD, DMD, and DMD2,
respectively. Their peak memory is $18.36$ GB for SMD + StepBridge
and $18.43$ GB for both DMD variants, compared with $20.97$, $20.69$,
and $20.77$ GB for the corresponding base students. Relative to the
four-step SMD reference ($3.78$ s), the measured StepBridge latency
is approximately $51.3\%$ lower. These results establish the preserved
inference evaluation budget and characterize the measured deployment costs.

The multi-seed VBench tables report means and standard deviations for
Total, Quality, and Semantic scores. Across the main 1.3B comparisons
and the supplementary ADV, rCM, and 14B SMD/DMD experiments,
StepBridge improves the mean Total score of every matched two-step
student. The detailed metric breakdowns characterize the trade-offs
between visual quality, semantic alignment, and temporal behavior.
Cross-seed variation is analyzed separately in
Sec.~\ref{sec:supp_extended_diversity}, using the LPIPS measurements
in Table~\ref{tab:cross_seed_diversity} and the qualitative seed grids.

\section{Additional Qualitative Results}
\label{sec:supp_qualitative_main}
\label{sec:supp_qualitative}

We present additional qualitative results to demonstrate the
effectiveness of StepBridge from three complementary perspectives:
(i) generation diversity across random seeds,
(ii) temporal dynamics and appearance consistency across video frames,
and (iii) fine-grained visual fidelity.
The displayed comparisons illustrate richer conditional generations,
coherent subject appearances during motion, and enhanced structural
and perceptual details under the original two-step inference budget.

\subsection{Generation Diversity across Random Seeds}
\label{sec:supp_extended_diversity}

Preserving generation diversity is particularly important in
aggressive few-step distillation, where the student must capture
a complex conditional distribution using only a limited number
of denoising evaluations.
Figures~\ref{fig:supp_seed_ballet} and~\ref{fig:supp_seed_piano}
compare generations across five random seeds for two representative
human-action prompts.
Each row corresponds to a generation method, and each column
represents an independent random seed.
We compare SMD, DMD, DMD2, rCM, and AnyFlow~\cite{zhang2026smd,yin2024dmd,yin2024dmd2,zheng2026rcm,anyflow2026}
with the three StepBridge-enhanced variants under the same two-step
inference budget.

\paragraph{Ballet dancing.}
Figure~\ref{fig:supp_seed_ballet} presents generations conditioned
on the prompt ``a person dancing ballet,''
highlighting diversity in articulated poses, costumes,
camera viewpoints, and stage environments.

The original SMD frequently produces similar warm-colored stage
backgrounds and dancer appearances across different seeds.
In contrast, SMD + StepBridge generates substantially richer
visual variations, including dark blue, black, cream-colored,
and white costumes, together with illuminated stage strips,
textured walls, and reflective floors.
The dancer's arm extension, body orientation, and camera-relative
scale also vary considerably, resulting in more distinctive
compositions while maintaining recognizable ballet poses.

DMD + StepBridge further enriches the diversity of articulated
body configurations and theatrical environments.
The generated dancers exhibit overhead arm poses, lateral leg
extensions, and different torso orientations, accompanied by
diverse costume designs and contrasting illumination conditions.
These variations produce visually distinct interpretations of
the same dancing activity.

Compared with the relatively consistent costume and stage
appearance of the original DMD2, DMD2 + StepBridge introduces
richer combinations of stage lighting, costume appearance,
subject orientation, and camera framing.
The resulting samples capture different visual realizations
of ballet dancing with clearly recognizable subject structures.

The rCM and AnyFlow results provide additional reference
points, with several samples sharing similar costume designs
and theatrical compositions.
In comparison, the StepBridge variants exhibit rich variation
across multiple visual attributes, including human appearance,
body configuration, environmental design, and illumination.
This diversity reflects an enhanced ability to represent
different plausible realizations of the conditional generation
distribution.

\begin{figure*}[t]
    \centering
    \includegraphics[width=0.95\textwidth]{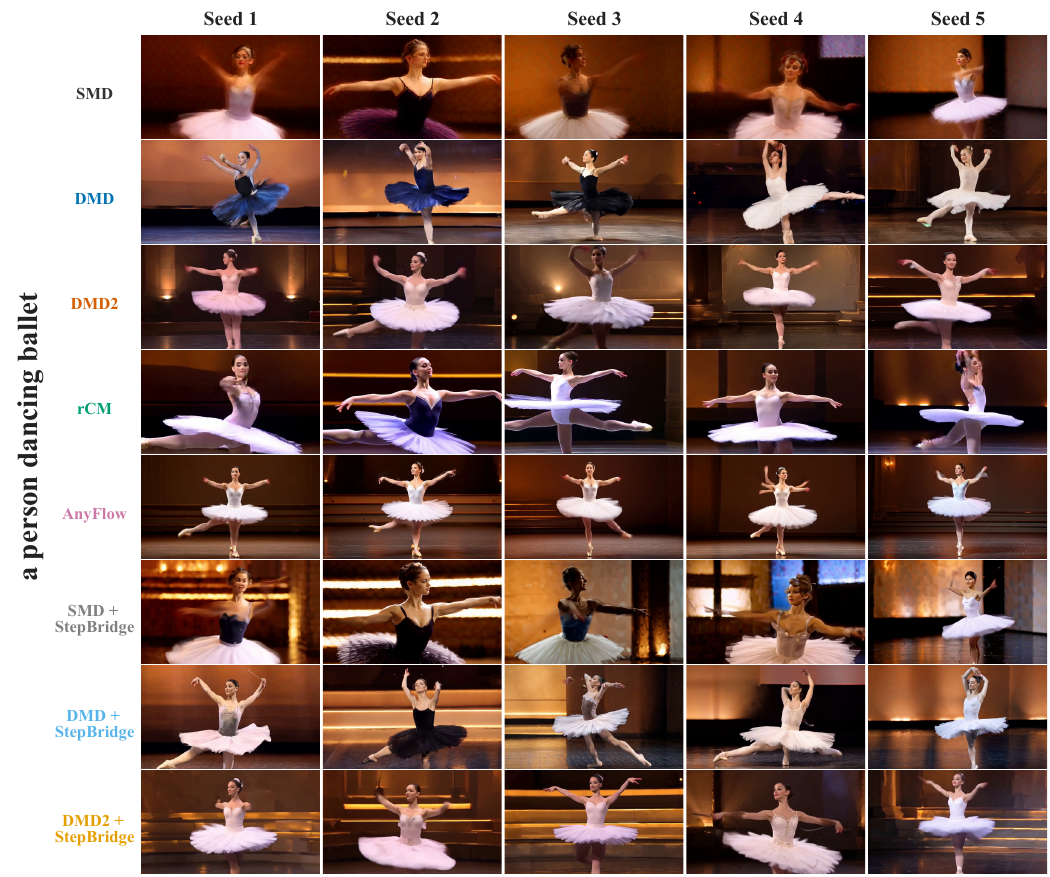}
    \caption{
    \textbf{Generation diversity across random seeds for ballet dancing.}
    All samples are conditioned on the prompt
    ``a person dancing ballet.''
    Columns correspond to five independent random seeds.
    StepBridge enriches variations in articulated poses,
    costumes, camera viewpoints, stage environments, and
    illumination while preserving the intended semantic content.
    }
    \label{fig:supp_seed_ballet}
\end{figure*}

\paragraph{Piano playing.}
Figure~\ref{fig:supp_seed_piano} considers the prompt
``a person playing the piano,''
which emphasizes diversity in human--object interactions,
instrument appearance, indoor environments, and camera viewpoints.

The original SMD samples predominantly depict a curly-haired
pianist beside a wooden piano in a similarly illuminated room.
SMD + StepBridge generates substantially more differentiated
indoor environments, including bookshelves, fireplaces,
patterned walls, sheet music, and varied furniture arrangements.
The pianist's clothing and appearance also exhibit greater
variation, while the camera framing ranges from broader
side views to closer perspectives emphasizing the keyboard
and the interaction between the hands and the instrument.

DMD + StepBridge produces diverse combinations of wooden
and dark-colored pianos, room layouts, and viewing directions.
Several samples emphasize the interaction between the hands
and keyboard, while others provide broader views of the
pianist and surrounding environment.
These variations enrich both the foreground subject and
the spatial composition of the generated scene.

DMD2 + StepBridge further enhances diversity through changes
in keyboard orientation, pianist appearance, camera distance,
and indoor illumination.
The generated samples capture different perspectives of
the same activity while maintaining coherent spatial
relationships between the pianist and the instrument.

Compared with the recurring visual compositions observed
in several rCM and AnyFlow samples, the StepBridge variants
produce a broader range of scene configurations and
human--object arrangements.
Together with the ballet examples, these results demonstrate
that StepBridge enhances conditional diversity across both
articulated human motion and structured object interactions.

The qualitative comparisons align with the quantitative
cross-seed evaluation in Table~\ref{tab:cross_seed_diversity},
where StepBridge increases the LPIPS~\cite{supp_zhang2018lpips} scores from
$0.636$ to $0.686$ for SMD,
from $0.632$ to $0.641$ for DMD,
and from $0.624$ to $0.630$ for DMD2.
The improvements across all three students demonstrate
the effectiveness of StepBridge in enriching the generated
sample distribution while maintaining semantic alignment
with the input prompts.

\begin{figure*}[t]
    \centering
    \includegraphics[width=0.95\textwidth]{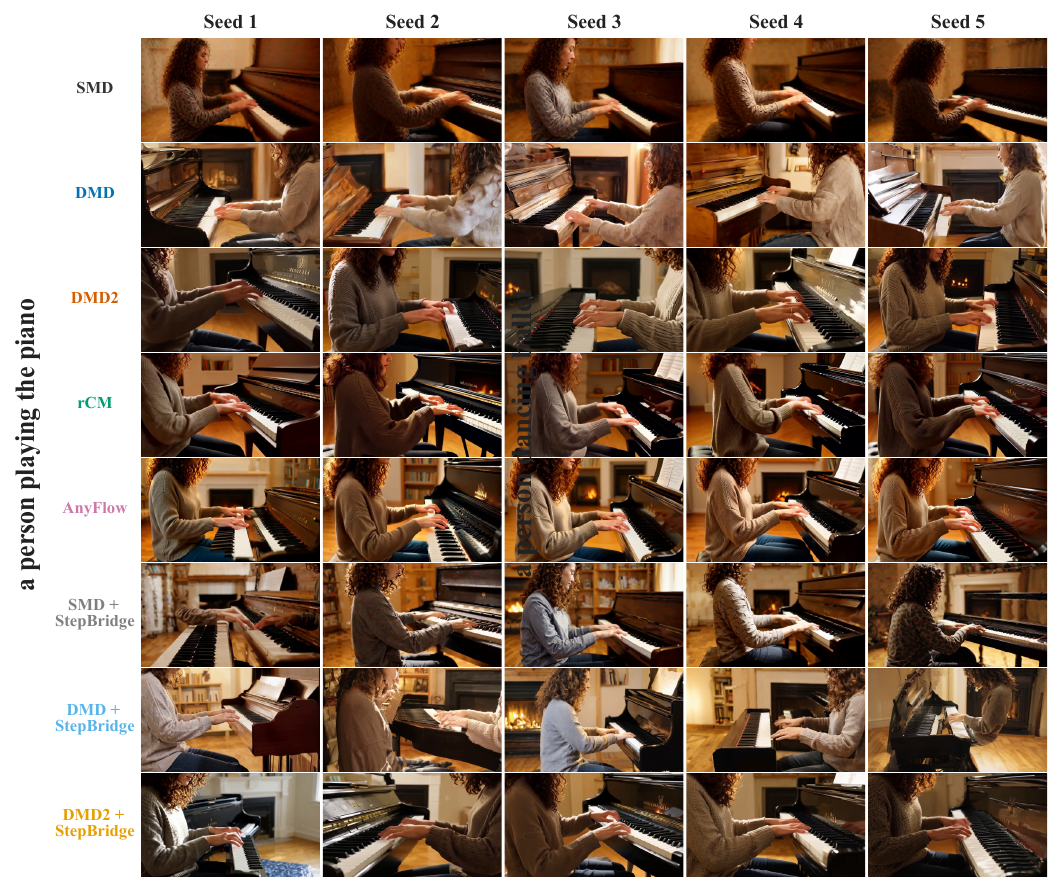}
    \caption{
    \textbf{Generation diversity across random seeds for piano playing.}
    All samples are conditioned on the prompt
    ``a person playing the piano.''
    StepBridge generates diverse subject appearances,
    instrument designs, camera perspectives, indoor layouts,
    and illumination conditions while maintaining coherent
    human--object interactions.
    }
    \label{fig:supp_seed_piano}
\end{figure*}

\subsection{Frame-wise Comparisons of Temporal Dynamics}
\label{sec:supp_temporal_dynamics}

We further examine the temporal generation capabilities of
StepBridge through frame-wise comparisons in
Figs.~\ref{fig:supp_bungee} and~\ref{fig:supp_robot_dance}.
The five columns correspond to temporally ordered frames
sampled from each generated video.
The selected prompts cover two complementary motion patterns:
large-scale changes in subject position and apparent size
during bungee jumping, and articulated whole-body motion
during robot dancing.
These comparisons highlight the ability of StepBridge
to combine meaningful temporal dynamics with coherent
subject appearance and scene structure.

\paragraph{Bungee jumping.}
Figure~\ref{fig:supp_bungee} presents frame sequences generated
for the prompt ``A person is bungee jumping.''
This activity involves complex changes in body posture,
camera-relative distance, and apparent subject scale,
together with interactions between the human subject,
safety harness, suspension ropes, and surrounding environment.

The original SMD exhibits blurred human contours and
less distinguishable equipment details as the subject
approaches the camera.
SMD + StepBridge generates a clearer temporal progression,
with recognizable helmet structures, dark-blue clothing,
and safety harnesses across the sampled frames.
The subject transitions from a relatively distant position
to a closer view with extended arms, while the harness
straps and surrounding forested landscape remain clearly
identifiable.
These improvements enhance the visual coherence of the
subject during substantial changes in apparent scale.

DMD + StepBridge produces expressive changes in knee
configuration, arm position, torso orientation, and facial
expression.
The helmet, clothing, and harness maintain recognizable
appearances throughout the displayed sequence.
The intermediate frames emphasize the approaching subject,
followed by further changes in camera-relative distance,
creating a convincing progression of the jumping activity.
The surrounding vegetation and river provide coherent
environmental context for the generated motion.

DMD2 + StepBridge further demonstrates strong appearance
consistency during large-scale motion.
The helmet markings, shoulder straps, and red suspension
elements remain distinguishable as the subject moves
closer to the camera.
Changes in arm extension and facial expression enrich
the temporal progression, while the forested background
maintains a coherent spatial layout.

Across the displayed comparisons, the StepBridge variants
combine pronounced temporal changes with clearer human
and equipment structures.
The preservation of these fine-grained visual elements
during substantial changes in subject scale illustrates
the effectiveness of StepBridge in generating coherent
and dynamic videos under a highly compressed inference budget.

\begin{figure*}[t]
    \centering
    \includegraphics[width=0.95\textwidth]{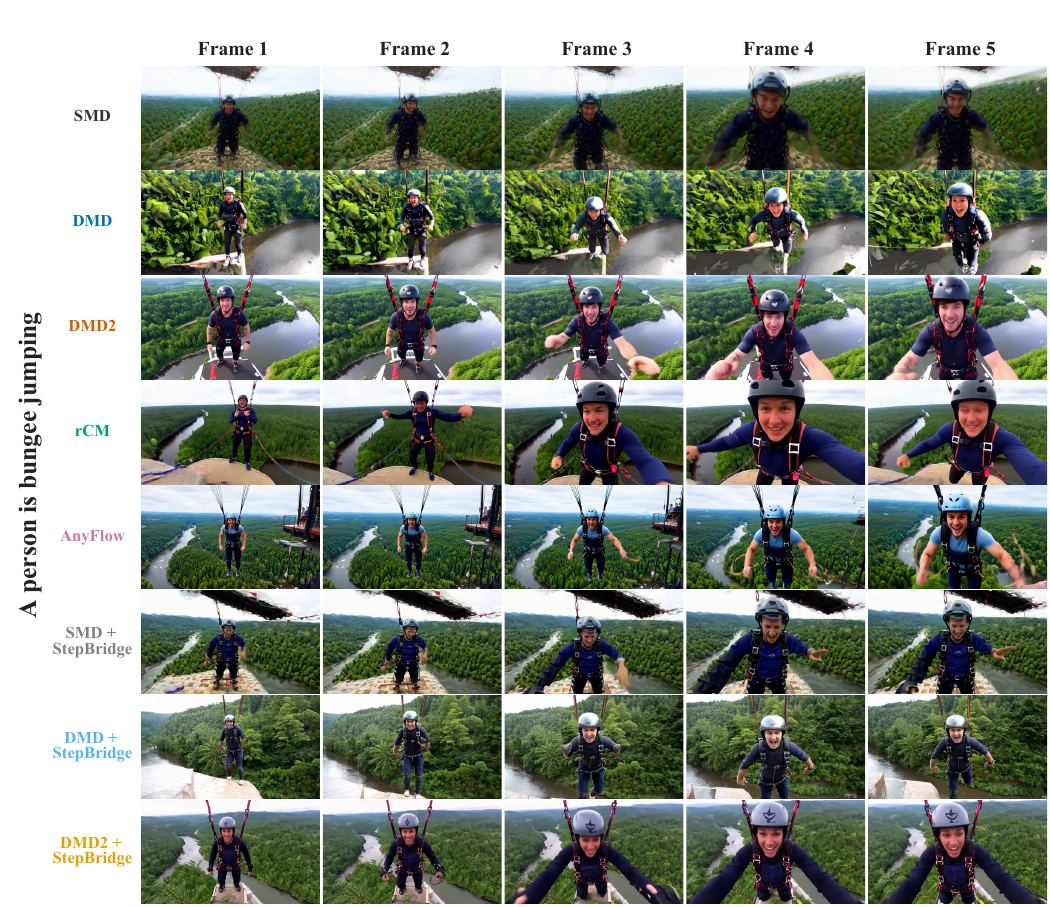}
    \caption{
    \textbf{Frame-wise comparison of large-scale human motion.}
    The prompt is ``A person is bungee jumping.''
    Columns show five temporally ordered frames from each
    generated video.
    StepBridge produces expressive changes in subject scale,
    body posture, and camera-relative position while maintaining
    coherent human appearance, safety equipment, and
    environmental structures.
    }
    \label{fig:supp_bungee}
\end{figure*}

\paragraph{Robot dancing.}
Figure~\ref{fig:supp_robot_dance} presents generations for
the prompt ``A person is robot dancing.''
This example emphasizes articulated body motion under
complex illumination, requiring the coordinated generation
of limb configurations, torso orientations, reflective
surfaces, and stage environments.

The original SMD generates a dark metallic figure against
a predominantly red background, reducing the visibility
of individual body components.
SMD + StepBridge produces a more visually distinctive
dancing figure within a richer stage environment containing
illuminated mirrors, colored light strips, and reflective
flooring.
The chest, shoulders, arms, and legs exhibit clearer
structural boundaries, making the articulated poses
more expressive and visually recognizable across frames.

DMD + StepBridge generates a particularly dynamic sequence
of articulated poses.
The figure transitions from an upright stance with bent
arms to a forward-leaning posture, followed by a lifted-leg
configuration and subsequent changes in torso orientation.
Throughout these movements, the metallic body appearance,
reflective floor, and red-and-cyan stage illumination
remain coherent.
The combination of expressive pose transitions and
consistent subject appearance demonstrates strong temporal
generation capabilities.

DMD2 + StepBridge produces a distinctive robotic figure
with cyan illumination around the chest and head,
together with a richly colored stage background.
The generated sequence exhibits coordinated changes in
arm position and body configuration while preserving
recognizable metallic surfaces and illuminated body
components.
The clear separation between the subject and the surrounding
stage further enhances the visual presentation of motion.

Together, the bungee-jumping and robot-dancing examples
demonstrate complementary advantages of StepBridge in
temporal generation.
The former highlights coherent subject appearance during
large changes in apparent scale and position, while the
latter illustrates expressive articulated motion under
complex illumination.
These frame-wise observations complement the VBench temporal and
motion measurements~\cite{supp_huang2024vbench} by illustrating how
subject structure and motion progression are expressed in individual
videos.

\begin{figure*}[t]
    \centering
    \includegraphics[width=0.95\textwidth]{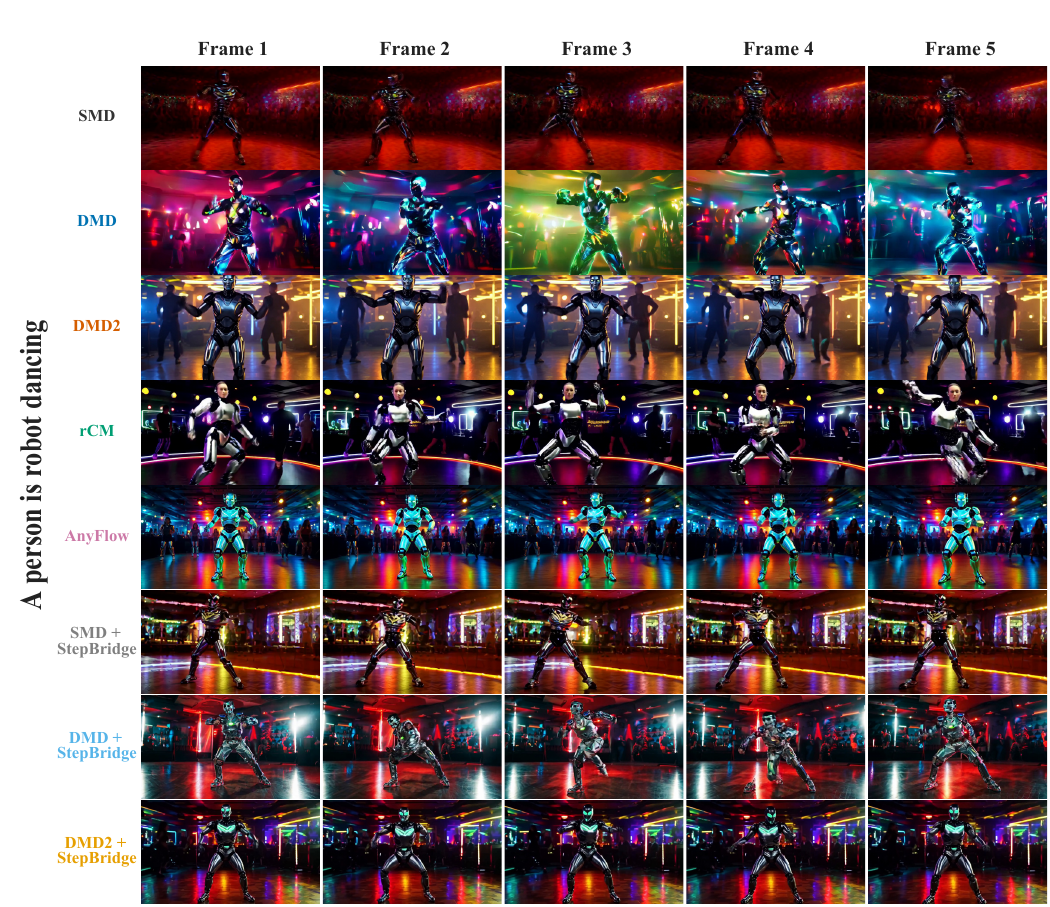}
    \caption{
    \textbf{Frame-wise comparison of articulated human motion.}
    The prompt is ``A person is robot dancing.''
    StepBridge generates expressive changes in limb configuration,
    torso orientation, and body stance while maintaining
    recognizable subject structures, metallic surface appearance,
    and coherent stage illumination across sampled frames.
    }
    \label{fig:supp_robot_dance}
\end{figure*}

\subsection{Fine-grained Visual Improvements with StepBridge}
\label{sec:supp_visual_details}

We further demonstrate the effectiveness of StepBridge
through direct visual comparisons with the corresponding
original two-step students.
Figures~\ref{fig:supp_smd_details}--\ref{fig:supp_dmd2_details}
present paired results for SMD, DMD, and DMD2~\cite{zhang2026smd,yin2024dmd,yin2024dmd2}, respectively.
The left column shows the original model, and the right
column presents its StepBridge-enhanced counterpart.

The selected examples cover two complementary visual domains:
a train traveling through a mountainous landscape and
a fire-breathing dragon flying through an urban environment.
The railway scenes emphasize rigid geometric structures,
architectural organization, and spatial relationships,
while the dragon scenes highlight complex organic geometry,
fine-grained textures, and interactions with intense
illumination.
Across all three students, StepBridge produces clearer
local structures, richer visual details, and more
coherent scene compositions.

\paragraph{Visual improvements on SMD.}
Figure~\ref{fig:supp_smd_details} demonstrates the substantial
visual improvements achieved by applying StepBridge to SMD.

In the train example, the original SMD exhibits entangled
structural patterns around the bridge arches and supporting
elements.
SMD + StepBridge produces a more organized railway scene
with clearly distinguishable diagonal supports, elongated
railway tracks, and well-defined architectural boundaries.
The foreground railway infrastructure is more effectively
separated from the surrounding vegetation and mountainous
terrain, strengthening the overall perspective and spatial
depth.
The prominent smoke above the locomotive further enriches
the visual composition and emphasizes the central subject.

In the dragon example, the extensive flame effects in the
original SMD obscure several anatomical structures and
surrounding buildings.
StepBridge generates a more expressive dragon with clearer
head contours, protruding spikes, segmented chest surfaces,
extended wings, and distinguishable claws.
The directional relationship between the mouth and the
emitted flame is more clearly represented, while the
darker body regions remain visually distinct from the
bright illumination.
The surrounding city also exhibits more recognizable
building facades and window structures.

These improvements enhance both the structural coherence
and semantic completeness of the generated scenes.
The qualitative observations align with the substantial
increase in VBench Total score from $81.02$ to $83.17$
reported in Table~\ref{tab:main_quality}, demonstrating
the effectiveness of StepBridge in enhancing the visual
capabilities of SMD.

\begin{figure}[t]
    \centering
    \includegraphics[width=\linewidth]{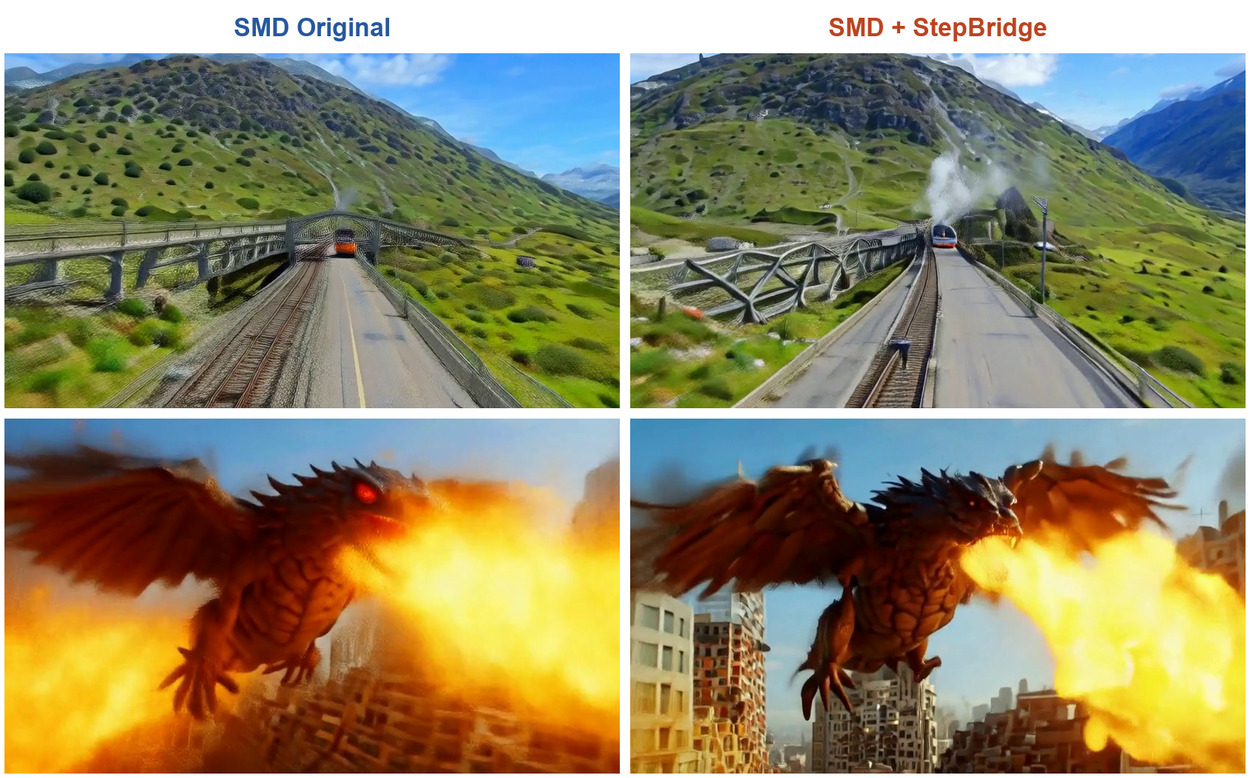}
    \caption{
    \textbf{Fine-grained visual improvements on SMD.}
    Left: original two-step SMD.
    Right: SMD + StepBridge.
    StepBridge enhances railway geometry, architectural
    organization, dragon anatomy, and foreground--background
    separation, producing more coherent structures and
    richer visual details.
    }
    \label{fig:supp_smd_details}
\end{figure}

\paragraph{Visual improvements on DMD.}
Figure~\ref{fig:supp_dmd_details} illustrates the effectiveness
of StepBridge in further enhancing a distribution-matching-based
two-step student.

In the railway example, DMD + StepBridge produces more
clearly organized masonry arches, supporting pillars,
and railway structures.
The large arch beneath the train exhibits a well-defined
curved profile, while the adjacent architectural components
form a coherent spatial arrangement.
The elongated train carriages, surrounding vegetation,
and exposed mountain surfaces contribute to a richer
representation of the landscape.
The improved separation between architectural and natural
structures strengthens the sense of perspective and
environmental realism.

In the dragon example, StepBridge enhances the organization
and appearance of complex anatomical structures.
The dragon exhibits a clearly defined facial profile,
prominent head spikes, recognizable jaws and teeth,
and richer surface textures around the neck and chest.
The extended wings and darker body regions remain visually
distinct under intense flame illumination.
Furthermore, the surrounding buildings retain recognizable
vertical edges, windows, and architectural details,
creating a more coherent interaction between the foreground
creature and its urban environment.

These results demonstrate the complementary benefits
of StepBridge beyond the original distribution-matching
objective of DMD.
The enhanced geometric organization, detailed object
appearance, and expressive illumination are consistent
with the quantitative improvement in VBench Total score
from $82.74$ to $83.78$ in Table~\ref{tab:main_quality}.

\begin{figure}[t]
    \centering
    \includegraphics[width=\linewidth]{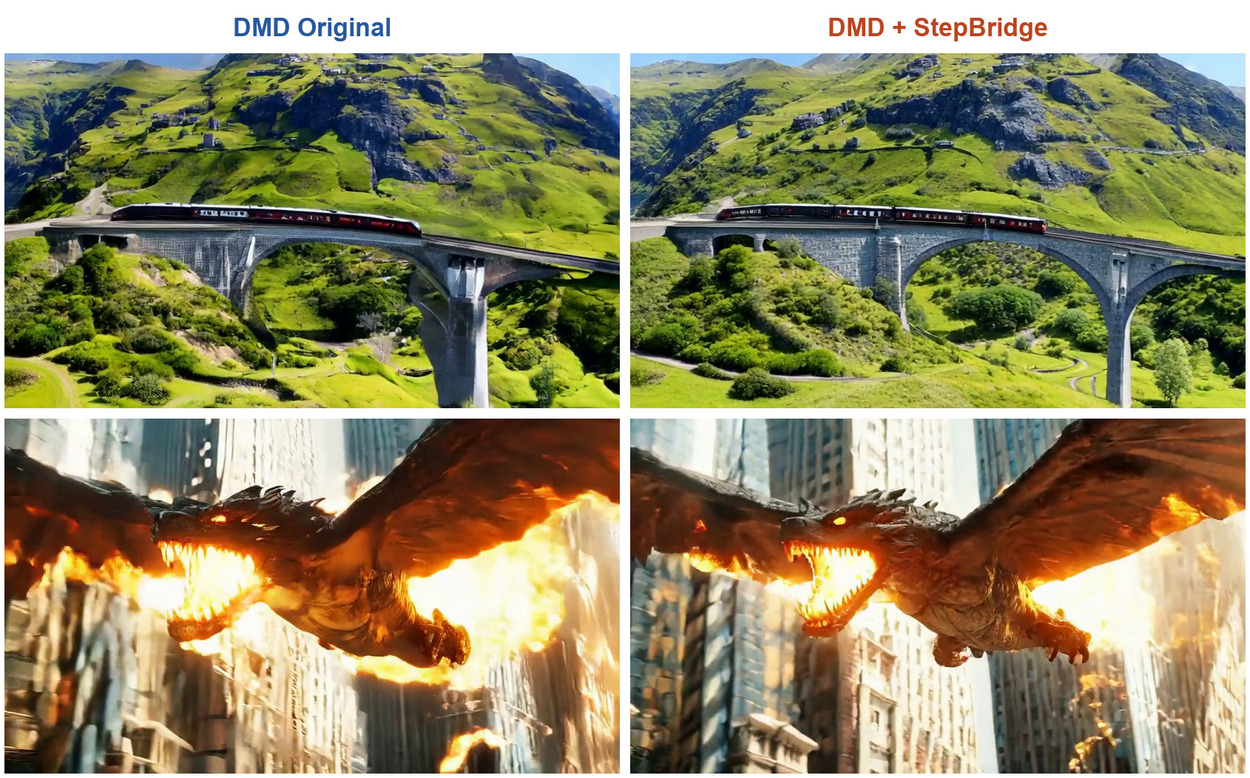}
    \caption{
    \textbf{Fine-grained visual improvements on DMD.}
    Left: original two-step DMD.
    Right: DMD + StepBridge.
    StepBridge produces more coherent masonry structures,
    detailed train appearances, expressive dragon anatomy,
    richer surface textures, and improved integration of
    complex lighting effects.
    }
    \label{fig:supp_dmd_details}
\end{figure}

\paragraph{Visual improvements on DMD2.}
Figure~\ref{fig:supp_dmd2_details} demonstrates the
effectiveness of StepBridge in further enhancing the
visual capabilities of DMD2.

In the train example, DMD2 + StepBridge generates a
well-organized architectural composition with clearly
defined railway tracks, curved arches, and supporting
pillars.
The converging tracks establish a strong visual perspective
toward the locomotive, while the prominent arch enriches
the spatial composition of the railway infrastructure.
The supporting structures remain distinguishable from
the surrounding vegetation, and the rocky formations,
green mountain slopes, and locomotive smoke contribute
to a detailed and visually engaging environment.

In the dragon example, StepBridge enhances the representation
of complex organic structures through a distinctive facial
profile, clearly articulated jaws, protruding head spikes,
and recognizable claws.
The segmented chest surfaces and extended wings provide
richer anatomical details, while the bright flame remains
coherently connected to the dragon's mouth.
The contrast between the dark-scaled creature, illuminated
fire, and surrounding architectural structures creates
an expressive composition with clear foreground--background
relationships.

The visual improvements demonstrate the effectiveness
of StepBridge in further strengthening an advanced
two-step student.
These results align with the quantitative improvements
reported in Table~\ref{tab:main_quality}, where StepBridge
increases the VBench Total score of DMD2 from $83.13$
to $83.31$, highlighting its applicability across
different base distillation objectives.

\begin{figure}[t]
    \centering
    \includegraphics[width=\linewidth]{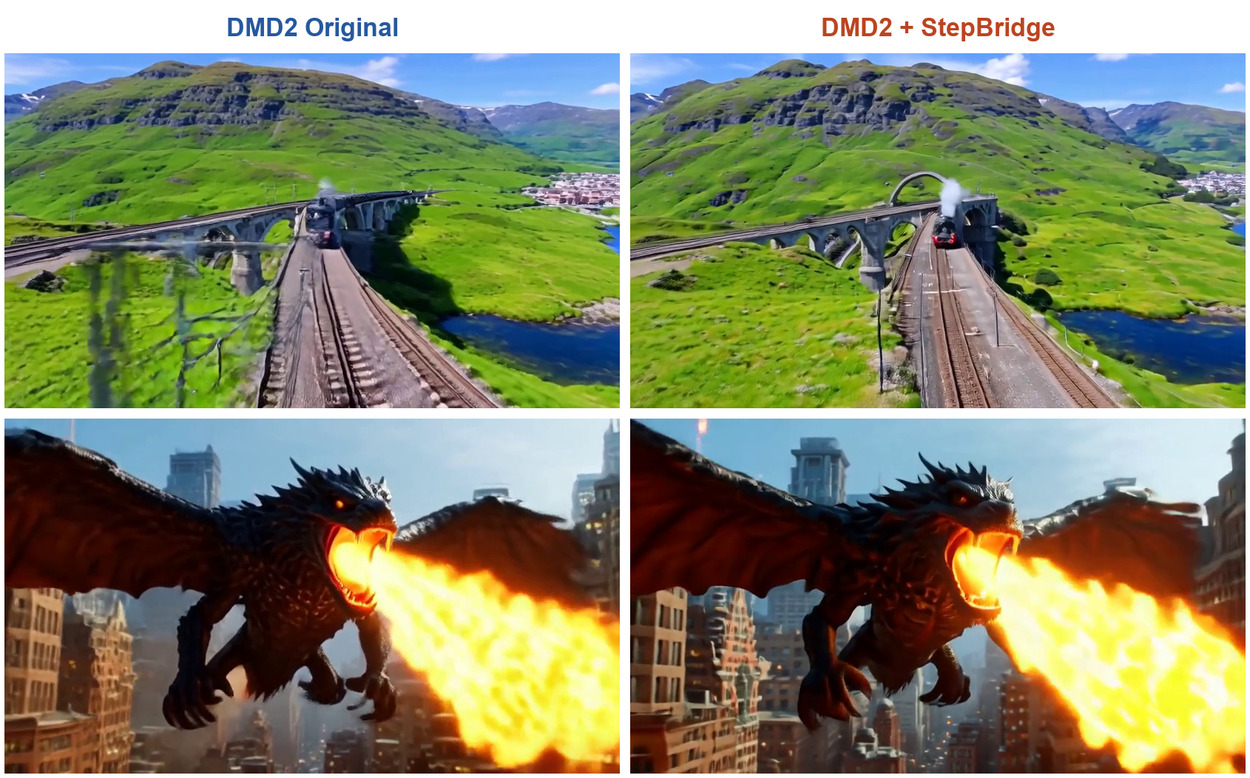}
    \caption{
    \textbf{Fine-grained visual improvements on DMD2.}
    Left: original two-step DMD2.
    Right: DMD2 + StepBridge.
    StepBridge further enhances architectural geometry,
    environmental details, dragon anatomy, surface textures,
    and spatial relationships, demonstrating its effectiveness
    on an advanced two-step student.
    }
    \label{fig:supp_dmd2_details}
\end{figure}

\paragraph{Discussion.}
The railway and dragon examples highlight complementary improvements
in rigid geometry, organic structures, local textures, and spatial
relationships across SMD, DMD, and DMD2. Together with the seed and
frame-wise comparisons, these examples connect the aggregate quality
and diversity gains to concrete visual characteristics. This is
consistent with the design of StepBridge, which integrates local
trajectory supervision and endpoint distribution alignment through
coordinated optimization. All enhancements are learned during
training, preserving the deployed two-step sampling procedure.

\section*{Limitations and Future Work}
\label{sec:supp_limitations}

Although StepBridge introduces no additional inference overhead,
the reference generator and auxiliary flow estimators incur
additional computational costs during training.
Its effectiveness also depends on the quality of the pre-distilled
reference generator, whose output distribution provides the
endpoint supervision signal.
While StepBridge consistently improves overall generation quality
across the evaluated distillation paradigms, the magnitude of
improvement varies with the underlying student model and
evaluation metric.
Our experiments primarily focus on two-step video generation,
leaving other sampling budgets and generative tasks less explored.
Furthermore, direct comparisons with recent approaches such as
DUET~\cite{li2026duet} and TMD~\cite{nie2026tmd} are limited by
the unavailability of their official implementations and pretrained
checkpoints at the time of our experiments, making controlled
comparisons under matched experimental settings difficult.
Future work will investigate more efficient training strategies,
extend StepBridge to a broader range of generative tasks and
sampling budgets, and explore its compatibility with emerging
distillation frameworks.

\phantomsection
\addcontentsline{stoc}{section}{Supplementary References}
\renewcommand{\refname}{Supplementary References}
{\small
    \putbib[main,supplementary_refs]
}
\end{bibunit}

\fi
\end{document}